\documentclass{article}
\usepackage[preprint]{neurips_2026}
\usepackage[T1]{fontenc}
\usepackage{microtype,graphicx,booktabs,xcolor,colortbl}
\usepackage{amsmath,amssymb,mathtools,amsthm,bm}
\usepackage{array,multirow,pifont,algorithm,algorithmic,caption,needspace}
\usepackage{hyperref}
\usepackage{wrapfig}
\setcitestyle{authoryear,round,citesep={;},aysep={},yysep={,}}
\renewcommand{\cite}[1]{\citep{#1}}
\DeclareMathSizes{9.1}{9.1}{7.2}{5}
\DeclareMathSizes{8.6}{8.6}{6}{5}
\DeclareMathSizes{8.4}{8.4}{6}{5}

\newcommand{\blue}[1]{#1}
\newcommand{\cnum}[1]{\raisebox{-0.2ex}{\ding{\the\numexpr181+#1\relax}}}
\definecolor{DMFRow}{HTML}{EFF2F3}
\definecolor{DMFLink}{HTML}{294D64}
\hypersetup{colorlinks=true,linkcolor=DMFLink,citecolor=DMFLink,urlcolor=DMFLink,
  pdftitle={DMF: Dual-Dynamics Modeling for Online 3D Human Reaction Generation},
  pdfauthor={Yuan Zhou, Luanyuan Dai, Jinxing Zhou, Qingshan Xu, Yanrong Guo, Shijie Hao, Beier Zhu, Richang Hong, Hanwang Zhang},
  pdfsubject={Preprint},pdfdisplaydoctitle=true}
\AddToHook{env/abstract/begin}{\setlength{\leftmargini}{17pt}}
\title{DMF: Dual-Dynamics Modeling for\\Online 3D Human Reaction Generation}
\author{
Yuan Zhou\textsuperscript{\rm 1}, Luanyuan Dai\textsuperscript{\rm 1}, Jinxing Zhou\textsuperscript{\rm 2}, Qingshan Xu\textsuperscript{\rm 3}, Yanrong Guo\textsuperscript{\rm 4},\\[2pt]
\textbf{Shijie Hao\textsuperscript{\rm 4}, Beier Zhu\textsuperscript{\rm 3}\thanks{Corresponding author.\newline Email: \mbox{yuan.zhou@ntu.edu.sg}.}, Richang Hong\textsuperscript{\rm 4}, Hanwang Zhang\textsuperscript{\rm 1}}\\[5pt]
{\small\normalfont \textsuperscript{\rm 1}Nanyang Technological University, Singapore}\\
{\small\normalfont \textsuperscript{\rm 2}Mohamed bin Zayed University of Artificial Intelligence, Abu Dhabi, United Arab Emirates}\\
{\small\normalfont \textsuperscript{\rm 3}University of Science and Technology of China, Hefei, China}\\
{\small\normalfont \textsuperscript{\rm 4}Hefei University of Technology, Hefei, China}}
\AddToHook{env/abstract/after}{\linespread{1.025}\selectfont}
\AddToHook{cmd/appendix/before}{\linespread{1}\selectfont}
\AddToHook{env/abstract/after}{\setlength{\parskip}{6pt}}
\begin{document}
\maketitle

\begin{abstract}
Online 3D human reaction generation aims to synthesize a person's reaction to a partner on the fly, where efficiency is as critical as quality. Existing methods usually cast it as a plain conditional generation problem, predicting the reactor's next pose from the combined past motions of the actor and the reactor. We argue, however, that these two motions play distinct roles in shaping the reaction: i) intrinsic dynamics---the reactor's own motion carries strong temporal dependencies, in that each pose is correlated with its recent history; and ii) extrinsic dynamics---the actor's motion acts as an external stimulus that determines how the reactor responds and may alter the motion of the reactor. We observe that collapsing them into an entangled conditioning signal prevents full exploitation of either and worsens the quality-efficiency trade-off. Thus, we propose reformulating the task as dual-dynamics modeling and introduce Dual-dynamics MeanFlow (\texttt{DMF}). It decomposes reaction generation into two simpler sub-problems, each solved by a dedicated flow: i) a self-driven flow generates a base motion from the reactor's own history, thereby capturing the intrinsic dynamics; and ii) a partner-driven flow aims to model the extrinsic dynamics and refine the base into the final reaction. This divide-and-conquer design allows \texttt{DMF} to reduce computation without sacrificing quality, e.g., achieving competitive FID against the recent ARMFlow on InterHuman and InterX with more than $3\times$FLOPs reduction and $2\times$speedup. Code is released on {\urlstyle{same}\mbox{\url{https://github.com/zhouyuan888888/DMF}}}.
\end{abstract}

\begin{figure}[H]
    \centering
     \includegraphics[width=.68\linewidth]{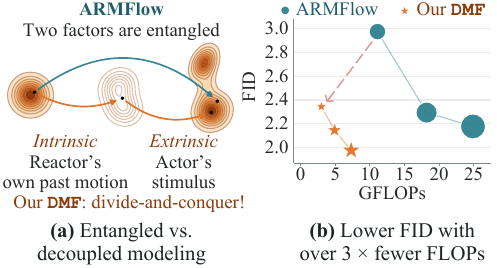}
    \caption{Comparison between our \texttt{DMF} and ARMFlow. By employing a divide-and-conquer scheme, \texttt{DMF} attains a lower FID than ARMFlow \cite{ARMFlow} in each model scale with over $3\times$fewer FLOPs. The results in the right panel are obtained on InterHuman; see Table~\ref{tab:3} for more details.}
    \label{fig:1}
\end{figure}

\section{Introduction}

3D human reaction generation, aiming to synthesize a person's reaction to a partner, has attracted growing research interest~\cite{InterFormer,CAMDM,ReGenNet}, with applications spanning interactive avatars, gaming, and human-robot interaction. Existing methods mainly focus on offline reaction generation. However, the online setting---where reaction motion is generated in a streaming manner, conditioned on the actor's motion observed so far and the reactor's own motion history---remains largely underexplored, despite its huge practical value.

Online 3D human reaction generation is harder than its offline counterpart,
as the reactor must keep pace with the actor without access to the full
action sequence, and efficiency is therefore as critical as quality. To pursue both quality and efficiency, ARMFlow~\cite{ARMFlow} casts reaction generation as an autoregressive process built on MeanFlow~\cite{MeanFlow}, which retains high generation quality with few-step sampling. It further employs a causal encoder to encode the combined past motions of the actor and the reactor, and a bootstrapping strategy to suppress error accumulation during generation. These designs enable ARMFlow to generate high-fidelity reactions with competitive efficiency, and establish it as a strong baseline for this task.

\begin{figure}[!t]
    \centering
    \includegraphics[width=.65\linewidth]{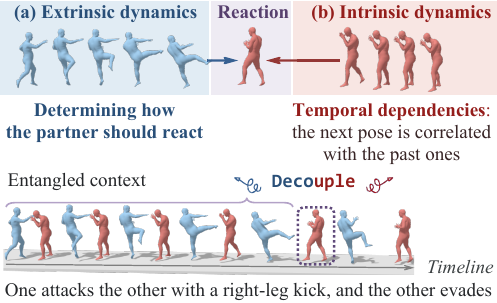}
    \caption{Online 3D human reaction generation is driven by both extrinsic and intrinsic dynamics. (a) Extrinsic dynamics: the actor's motion acts as an external stimulus that determines how the reactor responds; (b) intrinsic dynamics: each pose of the reactor is inherently correlated with its past motion. Existing methods collapse the two dynamics into an entangled context, whereas we model each separately.}
    \label{fig:2}
\end{figure}

ARMFlow, however, still treats online reaction generation as a plain conditional generation problem, predicting the reactor's next pose from the combined past motions of the actor and the reactor. This formulation is inherited from offline approaches, where it is indeed a natural choice, since the condition consists only of the actor's full motion sequence and the reactor's coherence is implicitly preserved by generating the entire reaction motion jointly. We argue that this choice is unsuitable for online reaction generation, because it is conditioned on both the actor's motion and the reactor's own motion history, which play distinct roles in shaping human reactions. As shown in Figure~\ref{fig:2}, the reactor's motion is governed by its intrinsic dynamics, evolving with strong temporal dependencies in which each pose is closely correlated with the preceding frames; by contrast, the actor's motion introduces extrinsic dynamics, acting as a real-time stimulus that determines how the reactor should respond and may alter the reactor's motion. Indiscriminately modeling the intrinsic and extrinsic dynamics through a single entangled conditioning signal prevents full exploitation of either, since the model must implicitly learn to distinguish between them, which costs extra computation and worsens the trade-off between quality and efficiency. It is thus natural to ask \textbf{whether generation efficiency can be further improved without sacrificing reaction quality}. We show that it can, once the dynamics are modeled in a divide-and-conquer way.

Specifically, we first reformulate online 3D human reaction generation as a dual-dynamics modeling process, separating the intrinsic dynamics from the extrinsic so that each can be modeled explicitly. We then introduce Dual-Dynamics MeanFlow (\texttt{DMF}), which factorizes the reaction generation task into two simpler sub-problems, each solved by a dedicated flow. We employ a self-driven flow to model the intrinsic dynamics from the reactor's own motion history, thereby exploiting temporal dependencies across frames to produce a base motion; we then use a partner-driven flow to model the extrinsic dynamics, so as to refine the base motion into the final reaction by considering the influence of the actor's behavior. As shown in Figure 1, this divide-and-conquer design enables our \texttt{DMF} to achieve a substantially better trade-off between quality and efficiency than ARMFlow, as it largely reduces the computation while generating reactions of comparable or better quality. \texttt{DMF} also reveals that the influence of the two dynamics is asymmetric over time. At the early stage of an interaction, the actor's motion tends to dominate the generation, as it guides how the reactor should respond; as the interaction unfolds, reactions can more readily be predicted from the reactor’s own past motion.

Here, we summarize the main contributions of our paper:
\begin{itemize}
\item We identify two distinct dynamics underlying online human reaction generation---the reactor's intrinsic dynamics and the actor-driven extrinsic dynamics---and accordingly reformulate the task as dual-dynamics modeling.
\item We propose \texttt{DMF} that factorizes the task into two sub-problems and solves them with two dedicated flows, a self-driven flow for the intrinsic dynamics and a partner-driven flow for the extrinsic. This divide-and-conquer design boosts efficiency without sacrificing quality.
\item Experiments on the InterHuman and InterX datasets show that \texttt{DMF} matches or even surpasses the prior method in generation quality while requiring less computation, e.g., achieving FID comparable to or better than ARMFlow with around $3\times$ FLOPs reduction and $2\times$ speedup.
\end{itemize}

\section{Related Work}
3D human reaction generation has attracted growing interest alongside recent advances in text-to-motion generation~\cite{zhang2024motiondiffuse,chen2023executing,zhong2023attt2m,wang2023fg,guo2024momask,zhang2023generating,flooddiffusion,tevet2022human}. Reactions, however, must often be produced on the fly, which favors online inference over offline, full-sequence synthesis and makes efficiency as critical as quality. Existing methods usually fail to meet this requirement. Most of them offer limited support for few-step generation~\cite{CAMDM,ReGenNet,Human-X,R2R}, leaving quality and efficiency hard to balance, and some provide no explicit mechanism to suppress error accumulation during autoregressive rollout~\cite{CAMDM,ReGenNet}. ARMFlow~\cite{ARMFlow} addresses both issues by building on an autoregressive MeanFlow and training it with a bootstrapping scheme, which mitigates prediction drift by guiding the model to tolerate accumulated errors \cite{chen2024diffusion}. Our work goes one step beyond ARMFlow and recasts online reaction generation as dual-dynamics modeling. By modeling intrinsic and extrinsic dynamics in a divide-and-conquer way, \texttt{DMF} further improves trade-off between efficiency and quality.

\section{Methodology}

\subsection{Preliminaries}
\noindent\textbf{Task definition.} Let the actor and reactor motions be denoted by $\mathbf{x}^a, \mathbf{x}^b \in \mathbb{R}^{N_1\times D_1}$, where $N_1$ is the number of motion frames and $D_1$ is the pose dimension. Online 3D human reaction generation aims to synthesize the reactor's motion $\mathbf{x}^b$ in a streaming manner, where each frame $\mathbf{x}^b_n$ is conditioned on the observed motions of the actor and the reactor, $[\mathbf{x}^a_1,\mathbf{x}^b_1,\ldots,\mathbf{x}^a_{n-1},\mathbf{x}^b_{n-1},\mathbf{x}^a_{n}]$. We use $\mathbf{a}, \mathbf{b} \in \mathbb{R}^{N_2 \times D_2}$ to denote the latent features of $\mathbf{x}^a,\mathbf{x}^b$ encoded by a VAE. As generation is performed in the latent space, we hereafter refer to $\mathbf{a},\mathbf{b}$ directly as the actor and reactor motions for brevity.

\noindent\textbf{MeanFlow.} Flow matching \cite{FlowMatching,liu2023flow} learns a velocity field that transports noise to data along a prescribed path. Given a data point $\mathbf{x}$ and noise $\bm{\epsilon}\sim\mathcal{N}(\mathbf{0},\mathbf{I})$, the linear path is defined as $\mathbf{z}_t=(1-t)\,\mathbf{x}+t\,\bm{\epsilon}$ with instantaneous velocity $v_t=\bm{\epsilon}-\mathbf{x}$. Sampling requires integrating the learned field from $t\!=\!1$ to $0$. To enable high-quality few-step sampling, MeanFlow models the average velocity over an interval $[r,t]$,
\begin{equation}
u(\mathbf{z}_t,r,t)=\frac{1}{t-r}\int_{r}^{t} v(\mathbf{z}_\tau,\tau)\,\mathrm{d}\tau .
\label{eq:1}
\end{equation}
Since directly evaluating the integral in Eq \eqref{eq:1} during training is impractical, MeanFlow differentiates it w.r.t.~$t$ to obtain the MeanFlow identity
\begin{equation}
u(\mathbf{z}_t,r,t)=v(\mathbf{z}_t,t)-(t-r)\,\tfrac{\mathrm{d}}{\mathrm{d}t}u(\mathbf{z}_t,r,t),
\end{equation}
where $\tfrac{\mathrm{d}}{\mathrm{d}t}u(\mathbf{z}_t,r,t)$ is the total derivative along the flow path and computed via a Jacobian-vector product ($\mathrm{JVP}$) with tangent $(v(\mathbf{z}_t,t),0,1)$. A network $u_{\bm{\theta}}$ is trained by minimizing
\begin{equation}
\mathbb{E}\,\lVert u_{\bm{\theta}}-\mathrm{sg}(u_{\mathrm{tgt}})\rVert^2.
\label{eq:2}
\end{equation}
$u_{\mathrm{tgt}}\!=\!v(\mathbf{z}_t,t)\!-\!(t\!-\!r)\mathrm{JVP}\!\left(u_{\bm{\theta}};(\mathbf{z}_t,r,t),(v(\mathbf{z}_t,t),0,1)\right)$ and $\mathrm{sg}(\cdot)$ denotes the stop-gradient operator. Once trained, $u_{\bm{\theta}}$ enables one-step sampling via $\mathbf{z}_0=\bm{\epsilon}-u_{\bm{\theta}}(\bm{\epsilon},0,1)$ with $\bm{\epsilon}\sim\mathcal{N}(\mathbf{0},\mathbf{I})$. Following ARMFlow \cite{ARMFlow}, we adopt MeanFlow as our generator due to its high efficiency.

\subsection{Rethinking Online 3D Human Reaction Generation}

\noindent\textbf{Revisiting ARMFlow.}
ARMFlow~\cite{ARMFlow} performs reaction generation autoregressively, where each reaction frame is conditioned on the combined motions of the actor and the reactor:
\begin{equation}
\mathbf{b}_n=\bm{\epsilon}-u_{\bm{\theta}}(\bm{\epsilon},0,1\mid\mathbf{a}_{1},\mathbf{b}_{1},...,\mathbf{a}_{n-1},\mathbf{b}_{n-1},\mathbf{a}_{n}),
\label{eq:4}
\end{equation}
where $\bm{\epsilon}\!\sim\!\mathcal{N}(\mathbf{0},\mathbf{I})$ and $\mathbf{b}_n$ denotes the generated $n$-th reaction frame. Eq~\eqref{eq:4} draws each reaction frame from the
conditional distribution $p(\mathbf{b}_n\mid\mathbf{b}_{1:n-1},\mathbf{a}_{1:n})$. It is consistent with the formulation of one-step sampling in Section 3.1.

\noindent\textbf{Limitations.}
We argue that the generation scheme in Eq~\eqref{eq:4} is ill-suited to online human reaction generation, since it conflates the reactor's past motion $\mathbf{b}_{1:n-1}$ and the actor's motion $\mathbf{a}_{1:n}$ into a single conditioning sequence, obscuring their distinct roles in shaping reactions. As analyzed in the introduction, the former carries the intrinsic dynamics, which means that each pose of the reactor is correlated with its recent history, while the latter serves as a real-time external stimulus that provides cues beyond the reactor’s own motion history and determines how the reactor should respond. Taking Figure~\ref{fig:2} as an example, the actor's kick, as the extrinsic stimulus, forces the reactor to evade; the evasion itself unfolds under the intrinsic dynamics, where each pose is highly correlated with its preceding ones. As these two factors are inherently different, Eq~\eqref{eq:4} brings two issues. First, the model receives no explicit guidance on modeling the intrinsic and the extrinsic dynamics, and thus has to distinguish the two patterns implicitly, which consumes extra computation and prevents it from fully exploiting either signal. Second, the two signals can interfere with each other; the actor's motion embeddings act as a disturbance to the learning of the temporal dependencies within the reactor's own motion. For example, as shown in Figure~\ref{fig:2}, entangling the kick with the evasion makes it harder for the model to capture the temporal dependencies within the reactor's motion, as the kick motion frames break the consistency of the evading poses.

\noindent\textbf{Dual-dynamics modeling.} These limitations motivate us to explicitly reformulate online human reaction generation as a dual-dynamics modeling process. We first introduce a variable $\mathbf{h}_n\!\sim\! p(\mathbf{b}_n \mid \mathbf{b}_{1:n-1})$, the base motion that is inferred solely from the reactor's own past motion. It represents a plausible next pose under the reactor's intrinsic dynamics (as reflected in its own motion history), without explicitly considering the stimulus from the actor's current motion $\mathbf{a}_n$. We also define $\mathbf{s}_n \coloneqq \mathbf{b}_n - \mathbf{h}_n$, and rewrite the reaction as
\begin{equation}
\mathbf{b}_n = \mathbf{h}_n + \mathbf{s}_n,
\label{eq:5}
\end{equation}
where $\mathbf{s}_n$ is the deviation of the reaction $\mathbf{b}_n$ from the base motion $\mathbf{h}_n$, i.e., the part of the reaction that cannot be inferred from the reactor's own history, and thus naturally serves as the term for modeling the extrinsic dynamics. We model $\mathbf{s}_n$ with the conditional distribution $p(\mathbf{b}_n - \mathbf{h}_n \mid \mathbf{h}_n, \mathbf{a}_{1:n})$, representing how the actor's stimulus alters the reactor's motion on top of the base $\mathbf{h}_n$. In this way, the intrinsic and extrinsic dynamics can be explicitly modeled.

We formalize the condition under which the decoupled scheme in
Eq~\eqref{eq:5} incurs no loss of modeling capacity.

\noindent\textbf{Assumption 1 (Sufficiency of the base motion).}
\emph{Given the base motion $\mathbf{h}_n$ inferred from the reactor's own past
motion $\mathbf{b}_{1:n-1}$, together with the actor's motion $\mathbf{a}_{1:n}$, the reactor's
history $\mathbf{b}_{1:n-1}$ brings no benefits about modeling
$\mathbf{s}_n$, i.e.,}
\begin{equation}
p(\mathbf{s}_n\mid\mathbf{h}_n,\mathbf{b}_{1:n-1},\mathbf{a}_{1:n})
=p(\mathbf{s}_n\mid\mathbf{h}_n,\mathbf{a}_{1:n}).
\end{equation}

\noindent\textbf{Proposition 1.}
\emph{Under Assumption~1, if the two flows fit their target conditionals, the distribution $\hat{p}$ induced by  Eq~\eqref{eq:5} can recover the conditional distribution in Eq~\eqref{eq:4}:}
\begin{align}
&\ \hat{p}(\mathbf{b}_n\mid\mathbf{b}_{1:n-1},\mathbf{a}_{1:n}) \notag\\
&=\!\int\! \underbrace{p(\mathbf{h}_n\mid\mathbf{b}_{1:n-1})}_{\text{\#Intrinsic dynamics}}\,
   \underbrace{p(\mathbf{s}_n\mid\mathbf{h}_n,\mathbf{a}_{1:n})}_{\text{\#Extrinsic dynamics}}\,
   \mathrm{d}\mathbf{h}_n \notag\\
&\overset{\text{Asm.\,1}}{=}\!\int\! p(\mathbf{h}_n\mid\mathbf{b}_{1:n-1})\,
   p(\mathbf{b}_n\!-\!\mathbf{h}_n\mid\mathbf{h}_n,\mathbf{b}_{1:n-1},\mathbf{a}_{1:n})\,
   \mathrm{d}\mathbf{h}_n \notag\\
&=\!\int\! p(\mathbf{h}_n\mid\mathbf{b}_{1:n-1})\,
   p(\mathbf{b}_n\mid\mathbf{h}_n,\mathbf{b}_{1:n-1},\mathbf{a}_{1:n})\,
   \mathrm{d}\mathbf{h}_n \notag\\
&\overset{\ast}{=}\ p(\mathbf{b}_n\mid\mathbf{b}_{1:n-1},\mathbf{a}_{1:n}),
\label{eq:completeness}
\end{align}
\emph{where $\ast$ holds by construction, since $\mathbf{h}_n$ is generated
from $\mathbf{b}_{1:n-1}$ alone and is thus independent of $\mathbf{a}_{1:n}$
given $\mathbf{b}_{1:n-1}$.}

\noindent Assumption~1 is motivated by our decoupled modeling framework. The base motion $\mathbf{h}_n$ is generated from the reactor's past motion $\mathbf{b}_{1:n-1}$ and summarizes what this history implies about the next frame. $\mathbf{s}_n$ models the gap between the real reaction $\mathbf{b}_n$ and $\mathbf{h}_n$, i.e., the part of the reaction that cannot be predicted from $\mathbf{b}_{1:n-1}$. As the self-driven flow already distills information from $\mathbf{b}_{1:n-1}$ into the base motion $\mathbf{h}_n$ passed to the partner-driven flow, reusing the full history in the latter yields little benefit in practice. Table~\ref{tab:4} and the supplementary material show that such conditioning does not help and can even degrade performance, suggesting that reusing the reactor's history may interfere with modeling the extrinsic dynamics. We thus treat the conditional independence in Assumption~1 as a modeling approximation. By separating the intrinsic and extrinsic dynamics, we design a new efficient framework for online reaction generation.

\begin{figure}[!t]
    \centering
    \includegraphics[width=1\linewidth]{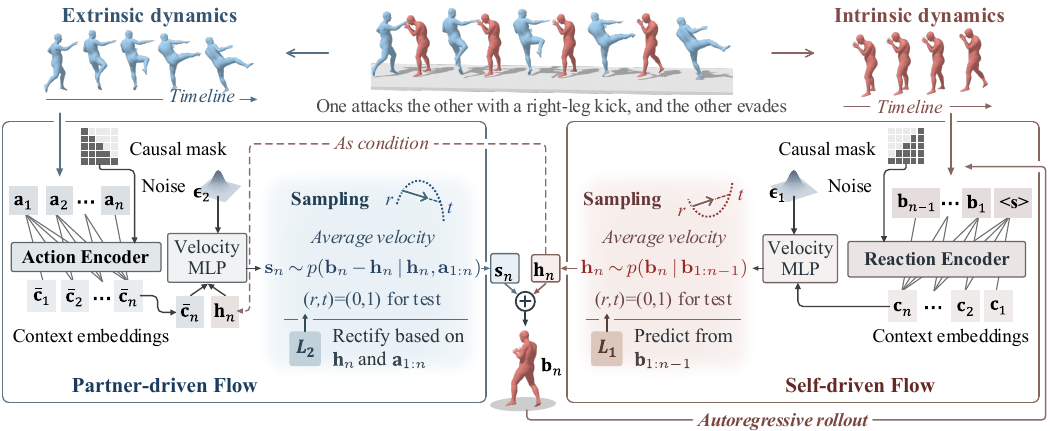}
    \caption{An illustration of Dual-Dynamics MeanFlow (DMF). The self-driven flow generates a base motion from the reactor's intrinsic dynamics, and the partner-driven flow further models the actor-driven extrinsic dynamics to produce the final reaction. ``\texttt{<s>}'' denotes a learnable start token. The two flows are trained with the losses $L_1$ and $L_2$ and sample in one step at test time.}
    \label{fig:3}
\end{figure}

\subsection{Dual-dynamics MeanFlow}
We introduce Dual-dynamics MeanFlow (\texttt{DMF}) that instantiates Eq~\eqref{eq:5} with a self-driven flow for $\mathbf{h}_n\sim p(\mathbf{b}_n \mid \mathbf{b}_{1:n-1})$ and a partner-driven flow for $\mathbf{s}_n\sim p(\mathbf{b}_n - \mathbf{h}_n \mid \mathbf{h}_n, \mathbf{a}_{1:n})$. As shown in Figure~\ref{fig:3}, to generate the $n$-th reaction frame, the self-driven flow first produces the base motion $\mathbf{h}_n$ from the reactor's own history $\mathbf{b}_{1:n-1}$, and the partner-driven flow then produces $\mathbf{s}_n$ from both $\mathbf{h}_n$ and the actor's motion sequence $\mathbf{a}_{1:n}$. Their sum $\mathbf{b}_n=\mathbf{h}_n+\mathbf{s}_n$ forms the final reaction frame and is appended to the history for the autoregressive generation of the next one. The generation of $\mathbf{h}_n$ and $\mathbf{s}_n$ follows the one-step MeanFlow sampling in Section~3.1:
\begin{align}
\mathbf{h}_n &= \bm{\epsilon}_1 - u_{\bm{\theta}_{1}}(\bm{\epsilon}_1,0,1 \mid \mathbf{b}_{1:n-1}),
\label{eq:7}\\
\mathbf{s}_n &= \bm{\epsilon}_2 - u_{\bm{\theta}_{2}}(\bm{\epsilon}_2,0,1 \mid \mathbf{h}_n, \mathbf{a}_{1:n}),
\label{eq:8}
\end{align}
where $\bm{\epsilon}_1, \bm{\epsilon}_2 \sim \mathcal{N}(\mathbf{0},\mathbf{I})$ are independent noises, $u_{\bm{\theta}_{1}}$ and $u_{\bm{\theta}_{2}}$ denote the average velocity networks of the two flows.
We inject text into our model in the same way as ARMFlow. For brevity, we omit the text condition from the equations here.

Below, we detail the training of each flow, again taking the generation of the $n$-th frame as an example.

\noindent\textbf{Self-driven flow.}
Following \citet{MeanFlow}, we construct the linear path
$\mathbf{h}_{n}^{t}=(1-t)\mathbf{b}_n+t\bm{\epsilon}_1$ with conditional instantaneous velocity $v_t=\bm{\epsilon}_1-\mathbf{b}_n$. We
train the velocity network $u_{\bm{\theta}_{1}}$ to regress onto the stop-gradient target
computed via a Jacobian-Vector Product ($\mathrm{JVP}$)
\begin{equation}
u^{\mathrm{tgt}}_{1}=v_t-(t-r)\,\mathrm{JVP}\big(u_{\bm{\theta}_{1}},(\mathbf{h}_{n}^{t},r,t),(v_t,0,1)\big),
\label{eq:9}
\end{equation}
where the condition $\mathbf{b}_{1:n-1}$ is omitted inside the
$\mathrm{JVP}$ for brevity, through minimizing
\begin{equation}
L_{1}=\mathbb{E}_{\mathbf{b}_n,\bm{\epsilon}_1,r,t}\big\|\,u_{\bm{\theta}_{1}}(\mathbf{h}_{n}^{t},r,t\mid\mathbf{b}_{1:n-1})\!-\!\mathrm{sg}(u^{\mathrm{tgt}}_{1})\big\|_2^2.
\label{eq:10}
\end{equation}
By excluding the actor's motion from its condition, the self-driven flow captures the reactor's temporal dependencies more efficiently
than the entangled formulation of Eq~\eqref{eq:4}.
However, it models only $p(\mathbf{b}_n\mid\mathbf{b}_{1:n-1})$ and thus omits the actor's influence; the partner-driven flow is utilized to compensate for this missing component. The training target for this correction is the deviation $\mathbf{b}_n-\mathbf{h}_n$. We sample the base motion $\mathbf{h}_n$ in one step using $u_{\bm{\theta}_{1}}$ in Eq~\eqref{eq:7} with $(r,t)=(0,1)$ and detach it before training the partner-driven flow.

\noindent\textbf{Partner-driven flow.}
We first measure the deviation between the real reaction $\mathbf{b}_n$ and the base motion obtained from the self-driven flow $\mathbf{h}_n$: $\mathbf{s}_n=\mathbf{b}_n-\mathbf{h}_n$. Then, we construct the analogous linear path
$\mathbf{s}_{n}^{t}=(1-t)\mathbf{s}_n+t\bm{\epsilon}_2$ with conditional instantaneous velocity
$\tilde{v}_t=\bm{\epsilon}_2-\mathbf{s}_n$. We train the velocity network $u_{\bm{\theta}_{2}}$ to regress onto the stop-gradient target
\begin{equation}
u_{2}^{\mathrm{tgt}}=\tilde{v}_t-(t-r)\,\mathrm{JVP}\big(u_{\bm{\theta}_{2}},(\mathbf{s}_{n}^{t},r,t),(\tilde{v}_t,0,1)\big),
\label{eq:11}
\end{equation}
by minimizing
\begin{equation}
L_{2}=\mathbb{E}_{\mathbf{b}_n,\mathbf{h}_n,\bm{\epsilon}_2,r,t}\big\|\,u_{\bm{\theta}_{2}}(\mathbf{s}_{n}^{t},r,t\mid\mathbf{h}_n,\mathbf{a}_{1:n})-\mathrm{sg}(u_{2}^{\mathrm{tgt}})\big\|_2^2.
\label{eq:12}
\end{equation}
By explicitly modeling this deviation, the partner-driven flow learns to adjust the base in response to the actor's behavior.

The two flows are trained jointly, where both $L_{1}$ and $L_{2}$ converge smoothly, as shown in Figure~\ref{fig:7}. Since our \texttt{DMF} runs autoregressively and predicts the upcoming frame from previously generated ones, we follow ARMFlow~\cite{ARMFlow} to adopt the bootstrapping scheme to mitigate error accumulation during inference.

\noindent\textbf{Efficiency gains.}
The efficiency advantage of our decomposition stems from how the motions of the actor and the reactor are processed by the model. Given a two-layer network, Eq~\eqref{eq:4} and our \texttt{DMF} employ different modeling strategies:
\begin{itemize}
\item The entangled modeling in Eq~\eqref{eq:4} feeds the model the motion sequence $[\mathbf{a}_1,\mathbf{b}_1,\dots,\mathbf{a}_n]$ of the actor and the reactor, forcing it to learn from both characters jointly;
\item Our \texttt{DMF} instead routes the reactor history $\mathbf{b}_{1:n-1}$ to one layer for modeling the intrinsic dynamics and the actor motion $\mathbf{a}_{1:n}$ to the other for capturing the extrinsic ones, where each layer processes about half of the tokens and takes an explicit role under its own training supervision.
\end{itemize}

\section{Experiments}

\subsection{Setup}

\noindent\textbf{Datasets and metrics.}
Following ARMFlow~\cite{ARMFlow}, we evaluate our method on two widely used human interaction datasets, InterHuman~\cite{interhuman} and InterX~\cite{interx}. They contain 7,779 and 11,388 two-person interaction sequences, respectively, each paired with a textual description of the interaction. InterHuman follows the HumanML3D format~\cite{HumanML3D} on the 22-joint AMASS skeleton~\cite{AMASS}, while InterX employs the 55-joint SMPL-X skeleton~\cite{SMPLX} with 6D joint rotations plus the root translation and orientation. For evaluation, we adopt the metric suite of \citet{interhuman}, including FID for motion fidelity, R-Precision and Multimodal Distance for text-motion alignment, Diversity for the overall variety of generated motions, and MultiModality for the variety under the same textual description.

\noindent\textbf{Compared baselines.}
ARMFlow~\cite{ARMFlow} serves as our primary baseline, since it is the state-of-the-art method for efficient online 3D human reaction generation. Following ARMFlow, we further compare our method against InterFormer~\cite{InterFormer}, ReGenNet~\cite{ReGenNet}, CAMDM~\cite{CAMDM}, and R2R~\cite{R2R}. We restrict our comparison to methods with publicly released code. We adopt the evaluation protocol of ARMFlow to evaluate our models. For the  baselines, we quote the results reported in ARMFlow, which were obtained by \citeauthor{ARMFlow}

\noindent\textbf{Implementation details.} We reuse the network architecture of ARMFlow.  We build our CNN-VAE using the same architecture as ARMFlow's VAE, with two convolutional downsampling blocks, 512/256 encoder/decoder channels, and a latent dimension of 256. Each velocity network comprises a context encoder and a mean-velocity predictor, implemented as a causal, skip-connected DiT ($5$ Transformer layers, $8$ attention heads) and a $3$-layer MLP, respectively. ARMFlow treats text descriptions as auxiliary information by injecting their CLIP embeddings~\cite{radford2021learning} into the DiT through adaptive layer normalization, and we follow this strategy in our method. All our models are built in PyTorch and trained on NVIDIA A6000 GPUs with AdamW, using a learning rate of $1\times10^{-4}$, a weight decay of $0.01$, and a batch size of $192$. The VAE is trained for $2000$ epochs on InterHuman and $800$ on InterX, and \texttt{DMF} for $200$ epochs on both datasets. During training, we draw the timesteps from a logit-normal distribution, set $r{=}t$ with probability $0.25$ so that the target reduces to the instantaneous velocity, and apply text dropout of $0.1$ for classifier-free guidance with scale $\omega{=}1.8$ on InterHuman and $\omega{=}1.6$ on InterX. Each evaluation is repeated $20$ times, and we report the mean with a $95\%$ confidence interval.

\subsection{Main Results}

\noindent\textbf{Quantitative results.} Tables~\ref{tab:1} and~\ref{tab:2} summarize the quantitative results of our method on InterHuman and InterX. \texttt{DMF} achieves a competitive FID on both datasets, lowering ARMFlow's $2.178$ to $1.977$ on InterHuman and $0.042$ to $0.037$ on InterX. On the other quality metrics, \texttt{DMF} performs on par with the strongest
baselines. Its R-Precision, MM Dist and Diversity are comparable to those of
ARMFlow, and it attains a higher MModality. CAMDM reaches the highest MModality but at a far worse FID. \texttt{DMF} uses $7.3$ GFLOPs per $100$ frames, less than a third of ARMFlow's $24.9$ GFLOPs. These results show that our \texttt{DMF} improves efficiency while maintaining the quality of reactions.

\begin{figure}[!t]
    \centering
\begingroup
\setlength{\unitlength}{1bp}%
\normalfont\rmfamily\upshape\fontsize{9.2bp}{9.7bp}\selectfont
\def\figFourLine#1#2#3{\put(#1,#2){\makebox[0pt][c]{#3}}}%
\def\figFourAction#1{\textcolor[rgb]{.03,.32,.47}{#1}}%
\def\figFourReaction#1{\textcolor[rgb]{.54,.115,.10}{#1}}%
\resizebox{.69\linewidth}{!}{%
\begin{picture}(238.5,174.25)%
\put(2.825,126.56152){\includegraphics[width=112bp]{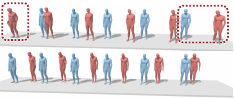}}%
\put(123.675,129.91429){\includegraphics[width=112bp]{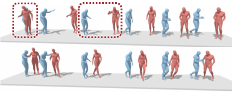}}%
\put(2.825,49.99227){\includegraphics[width=112bp]{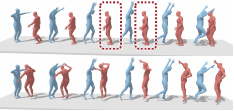}}%
\put(123.675,56.84817){\includegraphics[width=112bp]{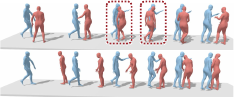}}%
\figFourLine{58.825}{117.91152}{\textbf{(a)} Two people stand}%
\figFourLine{58.825}{108.21152}{\figFourReaction{side by side}.}%
\figFourLine{179.675}{117.91152}{\textbf{(b)} After their \figFourReaction{communication},}%
\figFourLine{179.675}{108.21152}{the two people \figFourReaction{leave together}.}%
\figFourLine{58.825}{41.35}{\textbf{(c)} Two people}%
\figFourLine{58.825}{31.65}{are jubilantly celebrating}%
\figFourLine{58.825}{21.95}{by \figFourReaction{raising their hands}}%
\figFourLine{58.825}{12.25}{\figFourReaction{and jumping}}%
\figFourLine{58.825}{2.55}{\figFourReaction{up and down.}}%
\figFourLine{179.675}{49.05}{\textbf{(d)} One person \figFourAction{approaches}}%
\figFourLine{179.675}{39.75}{\figFourAction{the other and raises}}%
\figFourLine{179.675}{30.45}{\figFourAction{their left index finger,}}%
\figFourLine{179.675}{21.15}{\figFourAction{pointing it towards the other};}%
\figFourLine{179.675}{11.85}{the other \figFourReaction{step back and swings}}%
\figFourLine{179.675}{2.55}{\figFourReaction{their hands back and forth}.}%
\end{picture}%
}%
\endgroup
    \caption{Qualitative results produced by our \texttt{DMF}. For each example, the top row shows the results generated by ARMFlow, while the bottom row shows the results of \texttt{DMF}. Red dashed boxes highlight implausible reactions.}
    \label{fig:4}
\end{figure}

\noindent\textbf{Qualitative results.}
Figure~\ref{fig:4} shows qualitative results produced by our \texttt{DMF}. On these examples, \texttt{DMF} produces reactions that follow the actor more faithfully than ARMFlow. For example, in (a), ARMFlow (top row) fails to keep the two people standing side by side—the generated reactor drifts away from the actor at the end of the sequence (red dashed boxes)—whereas our \texttt{DMF} (bottom row) instead captures the interaction faithfully throughout the sequence. Additional qualitative results and a user study are provided in the supplementary material; please refer to it for more details.

\noindent\textbf{Quality-efficiency trade-off.} Table~\ref{tab:3} compares our \texttt{DMF} with ARMFlow at three model scales. The scales differ only in depth, where ARMFlow stacks $7$, $5$, and $3$ DiT layers with $5$-, $3$-, and $1$-layer MLP predictors for the default, small, and tiny variants; and each flow model of \texttt{DMF} uses $5$, $3$, and $1$ DiT layers with $3$-, $2$-, and $2$-layer velocity predictors accordingly.

\begin{table}[!t]
\centering
\caption{Quantitative results on InterHuman. We report GFLOPs per $100$ generated reaction frames cost by our \texttt{DMF} and the baselines. ``$\uparrow$'' (``$\downarrow$'') indicates that higher (lower) values are better, and ``$\rightarrow$'' indicates that values closer to the ground truth are better.}
\label{tab:1}
\renewcommand{\arraystretch}{1.15}
\fontsize{9.1}{10.4}\selectfont
\setlength{\tabcolsep}{0pt}
\begin{tabular}{>{\raggedright\arraybackslash}p{0.1300\linewidth}>{\centering\arraybackslash}p{0.0973\linewidth}>{\centering\arraybackslash}p{0.1077\linewidth}>{\centering\arraybackslash}p{0.1108\linewidth}>{\centering\arraybackslash}p{0.1108\linewidth}>{\centering\arraybackslash}p{0.1108\linewidth}>{\centering\arraybackslash}p{0.1075\linewidth}>{\centering\arraybackslash}p{0.1072\linewidth}>{\centering\arraybackslash}p{0.1179\linewidth}}
\toprule
{\fontsize{8.22}{10}\selectfont\textbf{Method}} & \mbox{\fontsize{8.22}{10}\selectfont\textbf{GFLOPs}\kern0.85pt{\fontsize{9}{10}\selectfont$\scriptstyle\downarrow$}} & \mbox{\fontsize{8.22}{10}\selectfont\textbf{FID}\kern0.85pt{\fontsize{9}{10}\selectfont$\scriptstyle\downarrow$}} & \mbox{\fontsize{8.22}{10}\selectfont\textbf{R-Prec@1}\kern0.85pt{\fontsize{9}{10}\selectfont$\scriptstyle\uparrow$}} & \mbox{\fontsize{8.22}{10}\selectfont\textbf{R-Prec@2}\kern0.85pt{\fontsize{9}{10}\selectfont$\scriptstyle\uparrow$}} & \mbox{\fontsize{8.22}{10}\selectfont\textbf{R-Prec@3}\kern0.85pt{\fontsize{9}{10}\selectfont$\scriptstyle\uparrow$}} & \mbox{\fontsize{8.22}{10}\selectfont\textbf{MM Dist}\kern0.85pt{\fontsize{9}{10}\selectfont$\scriptstyle\downarrow$}} & \mbox{\fontsize{8.22}{10}\selectfont\textbf{Diversity}\kern0.85pt{\fontsize{9}{10}\selectfont$\scriptstyle\to$}} & \mbox{\fontsize{8.22}{10}\selectfont\textbf{MModality}\kern0.85pt{\fontsize{9}{10}\selectfont$\scriptstyle\uparrow$}} \\[1.1pt]
\midrule
Ground Truth  &  --           & $0.273{\scriptstyle\pm.007}$ & $0.452{\scriptstyle\pm.008}$ & $0.610{\scriptstyle\pm.009}$ & $0.701{\scriptstyle\pm.008}$ & $3.755{\scriptstyle\pm.008}$ & $7.948{\scriptstyle\pm.064}$ & -- \\
\midrule
InterFormer & $32.8$ & $4.871{\scriptstyle\pm.049}$ & $0.302{\scriptstyle\pm.004}$ & $0.457{\scriptstyle\pm.004}$ & $0.542{\scriptstyle\pm.005}$ & $3.845{\scriptstyle\pm.001}$ & $7.482{\scriptstyle\pm.045}$ & $0.254{\scriptstyle\pm.029}$ \\
CAMDM  &    $ 170.4$      & $4.000{\scriptstyle\pm.046}$ & $0.335{\scriptstyle\pm.005}$ & $0.492{\scriptstyle\pm.005}$ & $0.587{\scriptstyle\pm.005}$ & $3.828{\scriptstyle\pm.001}$ & $7.547{\scriptstyle\pm.025}$ & $1.581{\scriptstyle\pm.026}$ \\
ReGenNet  & $23.2$  & $4.176{\scriptstyle\pm.085}$ & $0.355{\scriptstyle\pm.005}$ & $0.508{\scriptstyle\pm.005}$ & $0.600{\scriptstyle\pm.004}$ & $3.817{\scriptstyle\pm.001}$ & $7.480{\scriptstyle\pm.033}$ & $0.442{\scriptstyle\pm.012}$ \\
R2R &  $43.7$ & $2.795{\scriptstyle\pm.062}$ & $0.431{\scriptstyle\pm.005}$ & $0.591{\scriptstyle\pm.004}$ & $0.674{\scriptstyle\pm.004}$ & $3.793{\scriptstyle\pm.002}$ & $7.693{\scriptstyle\pm.028}$ & $0.517{\scriptstyle\pm.013}$ \\
ARMFlow &  $24.9$                      & $2.178{\scriptstyle\pm.054}$ & $0.441{\scriptstyle\pm.005}$ & $0.605{\scriptstyle\pm.005}$ & $0.699{\scriptstyle\pm.005}$ & $3.783{\scriptstyle\pm.002}$ & $7.745{\scriptstyle\pm.024}$ & $0.369{\scriptstyle\pm.008}$ \\
\rowcolor{black!6} \texttt{DMF} & $7.3$  & $1.977{\scriptstyle\pm.051}$ & $0.443{\scriptstyle\pm.006}$ & $0.607{\scriptstyle\pm.004}$ & $0.702{\scriptstyle\pm.006}$ & $3.781{\scriptstyle\pm.002}$ & $7.729{\scriptstyle\pm.029}$ & $0.450{\scriptstyle\pm.010}$ \\
\bottomrule
\end{tabular}
\end{table}

\begin{table}[!t]
\centering
\caption{Quantitative results on InterX. The notation is the same as in Table~\ref{tab:1}.}
\label{tab:2}
\renewcommand{\arraystretch}{1.15}
\fontsize{9.1}{10.4}\selectfont
\setlength{\tabcolsep}{0pt}
\begin{tabular}{>{\raggedright\arraybackslash}p{0.1300\linewidth}>{\centering\arraybackslash}p{0.0973\linewidth}>{\centering\arraybackslash}p{0.1077\linewidth}>{\centering\arraybackslash}p{0.1108\linewidth}>{\centering\arraybackslash}p{0.1108\linewidth}>{\centering\arraybackslash}p{0.1108\linewidth}>{\centering\arraybackslash}p{0.1075\linewidth}>{\centering\arraybackslash}p{0.1072\linewidth}>{\centering\arraybackslash}p{0.1179\linewidth}}
\toprule
{\fontsize{8.22}{10}\selectfont\textbf{Method}} & \mbox{\fontsize{8.22}{10}\selectfont\textbf{GFLOPs}\kern0.85pt{\fontsize{9}{10}\selectfont$\scriptstyle\downarrow$}} & \mbox{\fontsize{8.22}{10}\selectfont\textbf{FID}\kern0.85pt{\fontsize{9}{10}\selectfont$\scriptstyle\downarrow$}} & \mbox{\fontsize{8.22}{10}\selectfont\textbf{R-Prec@1}\kern0.85pt{\fontsize{9}{10}\selectfont$\scriptstyle\uparrow$}} & \mbox{\fontsize{8.22}{10}\selectfont\textbf{R-Prec@2}\kern0.85pt{\fontsize{9}{10}\selectfont$\scriptstyle\uparrow$}} & \mbox{\fontsize{8.22}{10}\selectfont\textbf{R-Prec@3}\kern0.85pt{\fontsize{9}{10}\selectfont$\scriptstyle\uparrow$}} & \mbox{\fontsize{8.22}{10}\selectfont\textbf{MM Dist}\kern0.85pt{\fontsize{9}{10}\selectfont$\scriptstyle\downarrow$}} & \mbox{\fontsize{8.22}{10}\selectfont\textbf{Diversity}\kern0.85pt{\fontsize{9}{10}\selectfont$\scriptstyle\to$}} & \mbox{\fontsize{8.22}{10}\selectfont\textbf{MModality}\kern0.85pt{\fontsize{9}{10}\selectfont$\scriptstyle\uparrow$}} \\[1.1pt]
\midrule
Ground Truth  &  --               & $0.002{\scriptstyle\pm.000}$ & $0.435{\scriptstyle\pm.005}$ & $0.628{\scriptstyle\pm.004}$ & $0.736{\scriptstyle\pm.004}$ & $3.574{\scriptstyle\pm.013}$ & $8.947{\scriptstyle\pm.078}$ & -- \\
\midrule
InterFormer & $101.9$  & $0.304{\scriptstyle\pm.009}$ & $0.301{\scriptstyle\pm.003}$ & $0.469{\scriptstyle\pm.003}$ & $0.571{\scriptstyle\pm.002}$ & $4.604{\scriptstyle\pm.009}$ & $8.579{\scriptstyle\pm.061}$ & $0.289{\scriptstyle\pm.009}$ \\
CAMDM &    $ 172.3$        & $0.429{\scriptstyle\pm.011}$ & $0.312{\scriptstyle\pm.004}$ & $0.480{\scriptstyle\pm.003}$ & $0.587{\scriptstyle\pm.003}$ & $4.468{\scriptstyle\pm.020}$ & $8.467{\scriptstyle\pm.072}$ & $1.460{\scriptstyle\pm.027}$ \\
ReGenNet &  $23.3$   & $0.071{\scriptstyle\pm.003}$ & $0.402{\scriptstyle\pm.005}$ & $0.584{\scriptstyle\pm.004}$ & $0.690{\scriptstyle\pm.004}$ & $3.843{\scriptstyle\pm.011}$ & $9.011{\scriptstyle\pm.053}$ & $0.738{\scriptstyle\pm.021}$ \\
R2R & $43.9$ & $0.063{\scriptstyle\pm.003}$ & $0.412{\scriptstyle\pm.005}$ & $0.598{\scriptstyle\pm.005}$ & $0.704{\scriptstyle\pm.004}$ & $3.745{\scriptstyle\pm.011}$ & $8.873{\scriptstyle\pm.055}$ & $1.074{\scriptstyle\pm.019}$ \\
ARMFlow &       $ 25.0$          & $0.042{\scriptstyle\pm.003}$ & $0.420{\scriptstyle\pm.004}$ & $0.606{\scriptstyle\pm.004}$ & $0.711{\scriptstyle\pm.004}$ & $3.728{\scriptstyle\pm.012}$ & $8.939{\scriptstyle\pm.071}$ & $1.203{\scriptstyle\pm.029}$ \\
\rowcolor{black!6} \texttt{DMF} & $7.3$  & $0.037{\scriptstyle\pm.003}$ & $0.421{\scriptstyle\pm.005}$ &  $0.608{\scriptstyle\pm.004}$ & $0.714{\scriptstyle\pm.006}$ & $3.708{\scriptstyle\pm.032}$ & $8.941{\scriptstyle\pm.084}$ & $1.217{\scriptstyle\pm.027}$ \\
\bottomrule
\end{tabular}
\end{table}

At each scale in the table, \texttt{DMF} attains a better FID than ARMFlow while using over $3\times$ fewer FLOPs and less than half the runtime; for example, the default \texttt{DMF} reduces the FLOPs from $24.9$ to $7.3$ GFLOPs and the runtime from $2.15$ to $0.94$ ms, yet still attains a relatively better FID. The two methods are comparable in R-Precision at the default scale, while \texttt{DMF} takes a clear lead at the small and tiny scales. Moreover, the performance of \texttt{DMF} declines more slowly as the model size decreases; from the default to the tiny variant, its FID increases by only $0.367$ and R-Prec@1 drops by $0.025$, whereas ARMFlow degrades by $0.795$ and $0.070$. Notably, \texttt{DMF}-S already achieves a comparable FID to the default ARMFlow with about $5\times$ fewer FLOPs. These results confirm that decomposing online reaction generation into two simpler sub-problems allows each to be solved more efficiently, enabling the model to achieve a better quality-efficiency trade-off. Note that the efficiency of a model is largely governed by its total FLOPs. With the divide-and-conquer design of \texttt{DMF}, the self- and partner-driven flows together require substantially fewer FLOPs than ARMFlow.

\begin{table}[!t]
\centering
\caption{Analysis of quality-efficiency trade-off.  ARMFlow and \texttt{DMF} refer to the default models, and ``-S'' and ``-T'' denote their small and tiny variants.  We report \texttt{DMF}'s GFLOPs and A6000 runtime per $100$ generated frames on InterHuman.}
\label{tab:3}
\renewcommand{\arraystretch}{1.15}
\small
\setlength{\tabcolsep}{2.8pt}
\resizebox{\linewidth}{!}{%
\begin{tabular}{l*{7}{c}}
\toprule
\textbf{Method} & \mbox{\textbf{Params}\kern0.85pt{\fontsize{9}{10}\selectfont$\scriptstyle\downarrow$}} & \mbox{\textbf{GFLOPs}\kern0.85pt{\fontsize{9}{10}\selectfont$\scriptstyle\downarrow$}} & \mbox{\textbf{Runtime}\kern0.85pt{\fontsize{9}{10}\selectfont$\scriptstyle\downarrow$}} & \mbox{\textbf{FID}\kern0.85pt{\fontsize{9}{10}\selectfont$\scriptstyle\downarrow$}} & \mbox{\textbf{R-Prec@1}\kern0.85pt{\fontsize{9}{10}\selectfont$\scriptstyle\uparrow$}} & \mbox{\textbf{R-Prec@2}\kern0.85pt{\fontsize{9}{10}\selectfont$\scriptstyle\uparrow$}} & \mbox{\textbf{R-Prec@3}\kern0.85pt{\fontsize{9}{10}\selectfont$\scriptstyle\uparrow$}} \\
\midrule
ARMFlow &   $65.89$ M & $24.9$ &  $2.15$ ms & $2.178\pm.054$ & $0.441\pm.005$ & $0.605\pm.005$ & $0.699\pm.005$ \\
\rowcolor{black!6} \texttt{DMF} &  $52.65$ M & $7.3$ &  $0.94$ ms   & $1.977\pm.051$ & $0.443\pm.006$ & $0.607\pm.004$ & $0.702\pm.006$ \\
ARMFlow-S & $ 49.09$ M & $ 18.2$ & $1.54$ ms &   $2.294\pm.045$  & $ 0.425\pm.006$ & $ 0.587\pm.006$ & $ 0.677\pm.005$ \\
\rowcolor{black!6} \texttt{DMF}-S & $35.98$ M & $4.9$ &  $0.65$ ms  &  $2.146\pm .035$ & $0.431\pm .005$ & $0.599\pm .005$ & $0.691\pm .006$ \\
ARMFlow-T & $32.29$ M & $11.1$ & $0.95$ ms &   $2.973\pm.051$ & $0.371\pm.006$ & $0.540\pm.004$ & $0.628\pm.005$ \\
\rowcolor{black!6} \texttt{DMF}-T & $27.84$ M & $3.0$ & $0.39$ ms  &  $2.344\pm.043$ & $0.418\pm.005$ & $0.587\pm.005$ &  $0.681\pm.005$  \\
\bottomrule
\end{tabular}}
\end{table}

\subsection{Analysis}

\begin{figure}[!t]
    \centering
    \includegraphics[width=.71\linewidth]{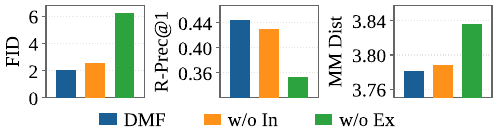}
    \caption{Ablation analysis of the dual dynamics. ``w/o In'' removes the intrinsic dynamics and models the reaction with the partner-driven flow alone, while ``w/o Ex'' removes the extrinsic dynamics and directly takes the base motion as the final reaction. Removing either degrades performance.}
    \label{fig:5}
\end{figure}

\noindent\textbf{Ablation of key components.} Our \texttt{DMF} decomposes reaction generation into two flows; a self-driven flow that models the reactor's own intrinsic dynamics, and a partner-driven flow that reshapes this base motion into the final reaction by considering the actor-induced extrinsic stimulus. Figure~\ref{fig:5} removes each in turn.
Dropping the self-driven flow (``w/o In'') and predicting the reaction from the partner-driven flow alone raises FID from $1.977$ to $2.508$ and lowers R-Prec@1 from $0.443$ to $0.429$. This is because the reactor's own motion carries rich temporal dependencies that benefit reaction generation. Dropping the partner-driven flow (``w/o Ex'')  also degrades performance; e.g., FID increases to $6.167$ and R-Prec@1 drops to $0.352$. These results validate that neither flow is redundant--each captures a distinct component of reactions, and combining them yields the best result.

Table~\ref{tab:4} further validates the two key designs of \texttt{DMF}. First, when the base motion is removed from the condition of the partner-driven flow (``$\mathbf{h}$-blind Ex''), FID degrades from $1.977$ to $5.176$. This is expected, since \texttt{DMF} leverages the extrinsic dynamics to rectify the deviation of the self-driven base motion from the real reaction, and the partner-driven flow can hardly perform this refinement without the base motion as the reference. Text descriptions usually improve motion quality \cite{In2In}, and we follow ARMFlow to inject text throughout online generation. We find that removing text from the self-driven flow barely affects the results, which suggests that the self-driven flow is not severely affected by text information. Second, when both flows condition on the past motions of the actor and the reactor (``Interleaved Conc.'' and ``Group Conc.''), FID does not improve but rises to $3.041$ and $3.392$, respectively. This indicates that the actor's motion brings no benefit to modeling the intrinsic dynamics, nor does the reactor's history to capturing the extrinsic ones; the interference between the two motion sequences instead degrades the model performance. In the supplementary material, we further apply the two concatenation operations to the self-driven and partner-driven flows separately, and the degradation persists. The results on the partner-driven flow hence empirically support the assumption in Section~3.2.

\begin{table}[!t]
\centering
\caption{Ablation study on the key designs of our \texttt{DMF}. ``$\mathbf{h}$-blind Ex'' indicates that the partner-driven flow no longer conditions on the base motion, and ``Text-blind In'' means that text is removed from the self-driven flow's condition. In ``Interleaved Conc.'' and ``Group Conc.'', both flows condition on the two characters' past motions, concatenated in interleaved and grouped order, respectively.}
\label{tab:4}
\renewcommand{\arraystretch}{1.15}
\small
\setlength{\tabcolsep}{8pt}
\begin{tabular}{l*{4}{c}}
\toprule
\textbf{Experiment} & \mbox{\textbf{FID}\kern0.85pt{\fontsize{9}{10}\selectfont$\scriptstyle\downarrow$}} & \mbox{\textbf{R-Prec@1}\kern0.85pt{\fontsize{9}{10}\selectfont$\scriptstyle\uparrow$}} & \mbox{\textbf{MM Dist}\kern0.85pt{\fontsize{9}{10}\selectfont$\scriptstyle\downarrow$}} & \mbox{\textbf{MModality}\kern0.85pt{\fontsize{9}{10}\selectfont$\scriptstyle\uparrow$}} \\
\midrule
\rowcolor{black!6} \texttt{DMF} & $1.977$ & $0.443$ & $3.781$ & $0.450$ \\
$\mathbf{h}$-blind Ex & $5.176$ & $0.346$ & $3.824$ & $1.077$ \\
Text-blind In & $1.958$ & $0.441$ & $3.784$ & $0.438$ \\
\midrule
Interleaved Conc. & 3.041 & 0.428  & 3.789 &  0.598 \\
Group Conc. & 3.392 & 0.423 & 3.795 & 0.626 \\
\bottomrule
\end{tabular}
\end{table}

\begin{figure}[!t]
    \centering
    \includegraphics[width=.65\linewidth]{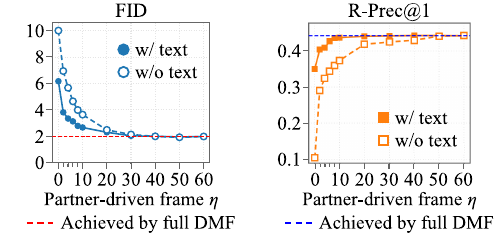}
    \caption{Analysis of the asymmetric influence of the intrinsic and extrinsic dynamics over time. Each marker corresponds to a full evaluation on the InterHuman test set under the hyperparameter $\eta$. $\eta$ means that, in each reaction sequence, the partner-driven flow adjusts only the first $\eta$ latent frames (i.e., $\mathbf{b}_n=\mathbf{h}_n+\mathbf{s}_n$ for $n\le\eta$), and the self-driven flow generates the rest alone (i.e., $\mathbf{b}_n=\mathbf{h}_n$ otherwise). In the ``w/o text'' setting, we remove the text condition from the self-driven flow to exclude the influence of text description.}
    \label{fig:6}
\end{figure}

\noindent\textbf{Influence of the two dynamics over time.}
To examine whether the two dynamics contribute equally throughout an interaction, we let the partner-driven flow refine only the first $\eta$ latent frames and leave all later frames to be generated by the self-driven flow alone. Figure~\ref{fig:6} reports FID and R-Prec@1 under varying $\eta$ in both the ``w/ text'' and ``w/o text'' settings. In the latter, the text condition is removed from the self-driven flow to exclude the influence of textual description. The extrinsic dynamics prove indispensable at the beginning. Excluding them entirely ($\eta=0$) degrades FID from around $2.0$ to $6.0$ in the ``w/ text'' setting and to $10.0$ in the ``w/o text'' setting, and R-Prec@1 drops from $0.44$ to $0.35$ and $0.10$, respectively. The degradation remains evident at $\eta=2$ and $4$, where FID stays around $3.8$ and $3.3$ in the ``w/ text'' setting and around $6.6$ and $5.7$ in the ``w/o text'' setting. At small $\eta$, ``w/o text'' performs worse than ``w/ text'', since the text description partially compensates for the information scarcity caused by missing the guidance of extrinsic dynamics. The ``w/ text'' setting comes close to the full model at $\eta=10$, where FID and R-Prec@1 reach around $2.6$ and $0.44$, and the ``w/o text'' setting at around $\eta=20$, where they reach $2.4$ and $0.42$.
As the reactor's motion history accumulates, the self-driven flow can often sustain a plausible reaction on its own. In the later stage, the two settings perform almost on par (``w/ text'' remains slightly better in R-Prec), which is consistent with the experiment in Table~\ref{tab:4}. We find that during sustained contact, the actor's motion remains important for reaction quality even late in the interaction. These observations indicate that the two dynamics play distinct roles in shaping the reaction motion, and both should be fully exploited. For qualitative results produced by the self-driven flow alone, please refer to our supplementary material.

\begin{figure}[!t]

    \centering
  \includegraphics[width=.6\linewidth]{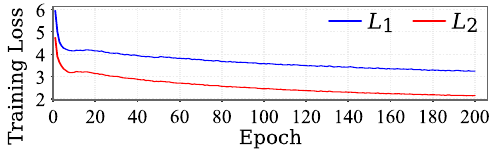}
    \caption{Training curves of $L_{1}$ and $L_{2}$. Both are recorded during training on InterHuman over $200$ epochs.}
    \label{fig:7}
\end{figure}

\noindent\textbf{Training stability.} Figure~\ref{fig:7} plots the training curves of $L_{1}$ and $L_{2}$, which supervise the training of the self-driven flow and the partner-driven flow, respectively. Both losses drop rapidly in the early epochs and then decrease smoothly; neither oscillates nor diverges throughout the training. This indicates that the two sub-problems induced by our decoupled framework can be stably optimized.

\section{Conclusion}
In this paper, we revisit online 3D human reaction generation and identify its dual-dynamics nature: the reactor's own history carries intrinsic dynamics, the actor's motion acts as an extrinsic stimulus, and entangling the two in a single conditioning signal severely limits modeling efficiency. We therefore reformulate the task as a dual-dynamics modeling process and introduce Dual-dynamics MeanFlow (\texttt{DMF}), which solves the two resulting sub-problems with a self-driven flow and a partner-driven flow. Experiments on InterHuman and InterX show that \texttt{DMF} achieves generation quality comparable to or better than that of ARMFlow, while requiring more than $3\times$fewer FLOPs and running $2\times$faster. In the future, we plan to extend the dual-dynamics modeling to multi-person and long-horizon 3D human reaction generation.

\section*{Acknowledgments}
This work is supported by the National Research Foundation, Singapore, under Grant No. NRF-NRFI10-2024-0004 and by the National Natural Science Foundation of China (NSFC) under Grant Nos. 62671234, 62676130, and 62603651.

\bibliographystyle{ieeenat_fullname}
\bibliography{references}
\clearpage
\makeatletter
\@ifundefined{wrapfigure}{%
  \let\DMFSavedDeclareOption\DeclareOption
  \let\DeclareOption\@undefined
  \input{wrapfig.sty}%
  \let\DeclareOption\DMFSavedDeclareOption
  \let\DMFSavedDeclareOption\@undefined
  \AtEndDocument{\WFclear}%
  \newcommand{\DMFwrapcaptiontype}[1]{\captionsetup{type=#1}}%
}{\let\DMFwrapcaptiontype\@gobble}
\makeatother
\appendix
\setcounter{equation}{0}
\setcounter{table}{0}
\setcounter{figure}{0}
\renewcommand{\theequation}{S\arabic{equation}}
\renewcommand{\thetable}{S\arabic{table}}
\renewcommand{\thefigure}{S\arabic{figure}}
\renewcommand{\theHequation}{supp.\arabic{equation}}
\renewcommand{\theHtable}{supp.\arabic{table}}
\renewcommand{\theHfigure}{supp.\arabic{figure}}

\clearpage
\raggedbottom
\linespread{0.97}\selectfont
\setcounter{topnumber}{1}
\makeatletter
\setlength{\@fptop}{0pt}
\makeatother
\providecommand{\DMFSuppPlotWidth}{0.76}
\providecommand{\DMFSuppPlateHeight}{.937}
\providecommand{\DMFSuppTitleGap}{6pt}
\providecommand{\DMFSuppContentsGap}{.2pt}
\providecolor{DMFRow}{gray}{.95}
\ifdefined\DMFplatebox\else\newsavebox{\DMFplatebox}\fi
\setlength{\parskip}{4.5pt plus .5pt minus .5pt}
\begingroup
\centering
\setlength{\parskip}{0pt}
{\fontsize{17}{19}\selectfont\bfseries
DMF: Dual-Dynamics Modeling
for\\ Online 3D Human Reaction Generation\par}
\vspace{5pt}
{\fontsize{14}{16}\selectfont Supplementary Material\par}
\endgroup
\vspace{\DMFSuppTitleGap}

\section*{Contents}
\makeatletter
\newcommand{\suppcontentsline}[3]{%
  \@dottedtocline{1}{#1}{0pt}{\hyperref[#3]{#2}}{\pageref{#3}}\vspace{\DMFSuppContentsGap}}
\makeatother
{\setlength{\parskip}{0pt}\hypersetup{hidelinks}\fontsize{9.1}{10.0}\selectfont
\suppcontentsline{0em}{\textbf{A\quad Justification of Assumption 1}}{app:assumption}
\suppcontentsline{1.5em}{A.1\, Bounded Error}{app:bounded-error}
\suppcontentsline{1.5em}{A.2\, Why $\varepsilon$ Stays Small in Our \texttt{DMF}}{app:small-error}
\suppcontentsline{0em}{\textbf{B\quad Justification of the Efficiency Improvement}}{sec:proofs-efficiency}
\suppcontentsline{0em}{\textbf{C\quad Additional Results}}{app:results}
\suppcontentsline{1.5em}{C.1\, The Asymmetric Influence of Extrinsic Dynamics}{app:asymmetry}
\suppcontentsline{1.5em}{C.2\, Extended Version of Table 4}{app:extended-table}
\suppcontentsline{1.5em}{C.3\, Ablating Text and Actor Motion}{sec:text_actor_ablation}
\suppcontentsline{1.5em}{C.4\, Additional Ablation of Dual-Dynamics Modeling}{app:additional-ablation}
\suppcontentsline{1.5em}{C.5\, Evaluation with Physical Metrics}{app:physical-metrics}
\suppcontentsline{1.5em}{C.6\, Evaluation on Contact-Rich Interactions}{sec:persistent_contact}
\suppcontentsline{1.5em}{C.7\, Additional Qualitative Results}{app:qualitative}
\suppcontentsline{0em}{\textbf{D\quad User Study}}{app:user-study}
\suppcontentsline{0em}{\textbf{E\quad Pseudocode}}{app:pseudocode}
\suppcontentsline{0em}{\textbf{F\quad Evaluation Metrics}}{app:metrics}
\suppcontentsline{0em}{\textbf{G\quad Extended Discussion of Related Work}}{app:related-work}
\suppcontentsline{0em}{\textbf{H\quad Limitations and Future Work}}{app:limitations}
}

\medskip

\section{Justification of Assumption 1}\label{app:assumption}
We first revisit Assumption 1 given in Section 3.2 of the main paper, which
formalizes the condition under which the divide-and-conquer scheme in Eq (5)
incurs no loss of modeling capacity. We then show that violating this
assumption incurs only a bounded cost, and explain why this cost stays small
in practice.

\smallskip
\noindent\textbf{Assumption 1 (Sufficiency of the base motion).}
\emph{Given the base motion $\mathbf{h}_n$ inferred from the reactor's own past
motion $\mathbf{b}_{1:n-1}$, together with the actor's motion $\mathbf{a}_{1:n}$, the reactor's
history $\mathbf{b}_{1:n-1}$ provides no benefit for modeling
$\mathbf{s}_n$, i.e.,}
\begin{equation}
p(\mathbf{s}_n\mid\mathbf{h}_n,\mathbf{b}_{1:n-1},\mathbf{a}_{1:n})
=p(\mathbf{s}_n\mid\mathbf{h}_n,\mathbf{a}_{1:n}).
\end{equation}

\smallskip
\noindent\textbf{Proposition 1.}
\emph{Under Assumption~1, if the two flows fit their target conditionals, the distribution $\hat{p}$ induced by Eq~(5) can recover the conditional in Eq~(4) of the main paper:}
\begin{align}
&\ \hat{p}(\mathbf{b}_n\mid\mathbf{b}_{1:n-1},\mathbf{a}_{1:n}) \notag\\
&=\!\int\! \underbrace{p(\mathbf{h}_n\mid\mathbf{b}_{1:n-1})}_{\text{\#Intrinsic dynamics}}\,
   \underbrace{p(\mathbf{s}_n\mid\mathbf{h}_n,\mathbf{a}_{1:n})}_{\text{\#Extrinsic dynamics}}\,
   \mathrm{d}\mathbf{h}_n \notag\\
&\overset{\text{Asm.\,1}}{=}\!\!\int\! p(\mathbf{h}_n\mid\mathbf{b}_{1:n-1})\,
   p(\mathbf{b}_n\!-\!\mathbf{h}_n\mid\mathbf{h}_n,\mathbf{b}_{1:n-1},\mathbf{a}_{1:n})\,
   \mathrm{d}\mathbf{h}_n \notag\\
&=\!\int\! p(\mathbf{h}_n\mid\mathbf{b}_{1:n-1})\,
   p(\mathbf{b}_n\mid\mathbf{h}_n,\mathbf{b}_{1:n-1},\mathbf{a}_{1:n})\,
   \mathrm{d}\mathbf{h}_n \notag\\
&\overset{\ast}{=}\ p(\mathbf{b}_n\mid\mathbf{b}_{1:n-1},\mathbf{a}_{1:n}),
\label{eq:supp-completeness}
\end{align}
\emph{where ``$\mathrm{Asm.}\,1$'' marks the step that invokes Assumption 1,
and ``$\ast$'' holds by construction, since $\mathbf{h}_n$ depends only on
$\mathbf{b}_{1:n-1}$ and is therefore independent of $\mathbf{a}_{1:n}$
given $\mathbf{b}_{1:n-1}$.}

\subsection{Bounded Error}\label{app:bounded-error}
Assumption~1 idealizes the real data distribution and may hold only approximately in practice. We now show that the decoupled scheme degrades gracefully in this case, as the induced error is bounded by the degree of the violation rather than failing abruptly. For brevity, we abbreviate the condition as $\mathbf{c}=(\mathbf{b}_{1:n-1},\mathbf{a}_{1:n})$ and, for a given $\mathbf{c}$, define
\begin{equation}
\delta(\mathbf{h}_n)=\mathrm{TV}\big(p(\mathbf{s}_n\mid\mathbf{h}_n,\mathbf{c}),\,p(\mathbf{s}_n\mid\mathbf{h}_n,\mathbf{a}_{1:n})\big),
\label{eq:delta}
\end{equation}
\begin{equation}
\varepsilon=\mathbb{E}_{\mathbf{h}_n\sim p(\mathbf{h}_n\mid\mathbf{b}_{1:n-1})}\big[\delta(\mathbf{h}_n)\big],
\label{eq:violation}
\end{equation}
where $\mathrm{TV}$ denotes the total variation distance and $\varepsilon$ measures the violation of Assumption~1 under the condition $\mathbf{c}$.

\smallskip
\noindent\textbf{Proposition 2 (Bounded error under violated Assumption~1).}
\emph{Suppose the two flows fit their target conditionals as in Proposition~1, while Assumption~1 is not required. Then, for every $\mathbf{c}$,}
\begin{equation}
\mathrm{TV}\big(\hat{p}(\mathbf{b}_n\mid\mathbf{c}),\,p(\mathbf{b}_n\mid\mathbf{c})\big)\le\varepsilon.
\label{eq:robustness}
\end{equation}

\noindent\textit{Proof.}
The induced and the true conditionals admit the same mixture form except for the second factor,
\begin{align}
\hat{p}(\mathbf{b}_n\mid\mathbf{c})&=\!\int\! p(\mathbf{h}_n\mid\mathbf{b}_{1:n-1})\,p(\mathbf{b}_n\!-\!\mathbf{h}_n\mid\mathbf{h}_n,\mathbf{a}_{1:n})\,\mathrm{d}\mathbf{h}_n,\notag\\
p(\mathbf{b}_n\mid\mathbf{c})&=\!\int\! p(\mathbf{h}_n\mid\mathbf{b}_{1:n-1})\,p(\mathbf{b}_n\!-\!\mathbf{h}_n\mid\mathbf{h}_n,\mathbf{c})\,\mathrm{d}\mathbf{h}_n,\notag
\end{align}
where the first line is the definition of the decoupled scheme, and the second follows from the law of total probability, the construction that $\mathbf{h}_n$ is generated from $\mathbf{b}_{1:n-1}$ alone, and the shift identity, none of which involves Assumption~1. Subtracting the two, applying the triangle inequality, integrating over $\mathbf{b}_n$, exchanging the order of integration, and substituting $\mathbf{s}_n=\mathbf{b}_n-\mathbf{h}_n$ at fixed $\mathbf{h}_n$ give
\begin{align}
&2\,\mathrm{TV}\big(\hat{p}(\mathbf{b}_n\mid\mathbf{c}),p(\mathbf{b}_n\mid\mathbf{c})\big)\notag\\
&=\!\int\!\big|\hat{p}(\mathbf{b}_n\mid\mathbf{c})-p(\mathbf{b}_n\mid\mathbf{c})\big|\,\mathrm{d}\mathbf{b}_n\notag\\
&\le\!\int\! p(\mathbf{h}_n\mid\mathbf{b}_{1:n-1})\!\int\!\big|p(\mathbf{s}_n\mid\mathbf{h}_n,\mathbf{a}_{1:n})\notag\\
&\qquad\quad-p(\mathbf{s}_n\mid\mathbf{h}_n,\mathbf{c})\big|\,\mathrm{d}\mathbf{s}_n\,\mathrm{d}\mathbf{h}_n\notag\\
&=\!\int\! p(\mathbf{h}_n\mid\mathbf{b}_{1:n-1})\,2\,\delta(\mathbf{h}_n)\,\mathrm{d}\mathbf{h}_n=2\,\varepsilon.\notag
\end{align}
Dividing both sides by two completes the proof. \hfill$\square$

\smallskip
\noindent Assumption~1 corresponds to $\varepsilon=0$, under which Proposition~2 recovers Proposition~1. A small violation hence translates into an equally small deviation at the distribution level, i.e., the decoupled scheme degrades gracefully rather than failing completely.

\textbf{We would like to note that strictly lossless modeling is seldom pursued in deep learning, and trading a bounded loss for substantial efficiency is a long-standing practice}:
\begin{itemize}
\item Quantization and pruning compress networks at a slight cost of accuracy~\cite{han2015deep,jacob2018quantization,esser2019learned};
\item Linear attention approximates the softmax attention to break the quadratic complexity~\cite{wang2020linformer,katharopoulos2020transformers,yang2024gated};
\item One-step generators, including the MeanFlow we build on, accelerate sampling by orders of magnitude with a mild loss of fidelity~\cite{MeanFlow,salimans2022progressive,yin2024one}.
\end{itemize}
The decomposition in our \texttt{DMF} follows the same philosophy as these prior methods. As shown in Table~3 of the main paper, \texttt{DMF} uses over $3\times$ fewer FLOPs and runs more than $2\times$ faster than ARMFlow, while preserving the same level of generation quality. The theoretically bounded loss incurs no quality degradation in practice, and the efficiency gain stays real. Proposition~2 bounds the error theoretically at the distribution level. In the following, we further explain why this bounded error has little impact at the model level.

\subsection{Why \texorpdfstring{$\varepsilon$}{ε} Stays Small in Our \texttt{DMF}}\label{app:small-error}

Proposition~2 attributes the entire potential loss of the decomposition to $\varepsilon$, i.e., the extra information that $\mathbf{b}_{1:n-1}$ carries about $\mathbf{s}_n$ beyond $(\mathbf{h}_n,\mathbf{a}_{1:n})$. The smallness of this quantity is not accidental but rooted in the design of our \texttt{DMF}, as the following reasons explain.

\smallskip
\noindent\textbf{Reason 1 (Self-driven flow sufficiently exploits $\mathbf{b}_{1:n-1}$).}
The self-driven flow is trained exactly on $p(\mathbf{b}_n\mid\mathbf{b}_{1:n-1})$, i.e., to predict the upcoming frame $\mathbf{b}_n$ from $\mathbf{b}_{1:n-1}$ as in next-token prediction. The base motion $\mathbf{h}_n$ hence distills what $\mathbf{b}_{1:n-1}$ can say about $\mathbf{b}_n$, and the deviation $\mathbf{s}_n=\mathbf{b}_n-\mathbf{h}_n$ represents the part that the history fails to predict, which is dominated by the influence of the actor. Since the self-driven flow already fully exploits the reactor's motion history $\mathbf{b}_{1:n-1}$, reusing this history in the partner-driven flow brings little additional benefit.

\smallskip
\noindent\textbf{Reason 2 (Partner-driven flow learns to correct imperfect $\mathbf{h}_n$).}
The supervision of the partner-driven flow is itself a correction signal, since the training target is exactly the gap between the ground-truth reaction and the base motion sampled on the fly, i.e., $\mathrm{target}=\mathbf{b}_n-\mathbf{h}_n$. Training on this target inherently teaches the flow to tolerate the imperfection of $\mathbf{h}_n$ and to correct it toward $\mathbf{b}_n$ with the information from the actor $\mathbf{a}_{1:n}$. Hence, even when $\mathbf{h}_n$ fails to compress $\mathbf{b}_{1:n-1}$ perfectly, the resulting error has already been exposed in the training targets, and the partner-driven flow has learned to pull such an $\mathbf{h}_n$ back to the real reaction based on $\mathbf{a}_{1:n}$.

\noindent\textbf{Reason 3 (Actor stream backs up the actor-induced part of history).}
The information that $\mathbf{b}_{1:n-1}$ carries about $\mathbf{s}_n$ splits into two parts.
The first part reflects how the actor has shaped the reaction so far. Since every past frame
$\mathbf{b}_i$ ($i<n$) was produced in response to the actor's motion $\mathbf{a}_{1:i}$, this
part is highly redundant with $\mathbf{a}_{1:n}$, and the partner-driven flow recovers it from
its own condition even when $\mathbf{h}_n$ fails to encode it. The second part reflects the
reactor's own choices, e.g., the response it has already chosen among several plausible ones. The actor stream carries no information about this part; it instead persists in the reactor's current
state and is hence largely summarized by $\mathbf{h}_n$, as Reason 1 explains. Only one kind of information escapes both conditions: reactor-private structure from the distant past that no longer shows in the current motion. Since human motion carries strong temporal dependencies and each pose is mostly
governed by its recent history, information from the distant past rarely
influences the residual $\mathbf{s}_n$,
leaving little long-range structure hidden from $\mathbf{h}_n$ and
$\mathbf{a}_{1:n}$ and keeping $\varepsilon$ small.

\smallskip
Reasons~1, ~2, and 3 stem from the design of our framework, and the following is drawn from our empirical findings.

\smallskip
\noindent\textbf{Reason 4 ($\mathbf{a}_{1:n}$ and $\mathbf{b}_{1:n-1}$ interfere more than they contribute).}
The actor motion and the reactor motion are each coherent within their own sequences, yet the two can differ greatly from each other. Once mixed into one input, the coherence of both is broken, and the two sequences interfere with each other. We empirically observe this in experiments.

\smallskip
\begin{table}[!t]
\centering
\caption{\textbf{Empirical evidence of interference between the motion sequences of the actor and the reactor.} ``Self''/``Partner'' mark whether the self-driven\,/\,partner-driven flow conditions on both the past motions of the actor and the reactor, which are concatenated either by interleaving them frame by frame (``Interleaved Conc.'') or by placing one character's entire sequence before the other's (``Group Conc.''). The experiments are conducted on InterHuman.}
\label{supp_tab:a1}
\setlength{\tabcolsep}{2.94pt}
\renewcommand{\arraystretch}{1.21}
\fontsize{8.6}{10.3}\selectfont
\medmuskip=1mu
\begin{tabular*}{\linewidth}{@{\extracolsep{\fill}}lccccccc@{}}
\toprule
\textbf{Experiment} & \textbf{Partner} & \textbf{Self} & \mbox{\textbf{FID}\kern0.85pt{\fontsize{9}{10}\selectfont$\scriptstyle\downarrow$}} & \mbox{\textbf{R-Prec@1}\kern0.85pt{\fontsize{9}{10}\selectfont$\scriptstyle\uparrow$}} & \mbox{\textbf{MM Dist}\kern0.85pt{\fontsize{9}{10}\selectfont$\scriptstyle\downarrow$}} & \mbox{\textbf{Diversity}\kern0.85pt{\fontsize{9}{10}\selectfont$\scriptstyle\to$}} & \mbox{\textbf{MModality}\kern0.85pt{\fontsize{9}{10}\selectfont$\scriptstyle\uparrow$}} \\
\midrule
Ground Truth  &  --  & -- & $0.273\pm.007$ & $0.452\pm.008$ & $3.755\pm.008$ & $7.948\pm.064$ & -- \\
\rowcolor{DMFRow}  \texttt{DMF} & -- & -- & $1.977\pm.051$ & $0.443\pm.006$ & $3.781\pm.002$ & $7.729\pm.029$ & $0.450\pm.010$ \\
\midrule
\texttt{DMF} + Interleaved Conc. & \checkmark & & $2.971\pm .059$  &  $0.426\pm .005$ & $3.782\pm .001$ & $7.727\pm .028$ & $0.611\pm .016$ \\
\texttt{DMF} + Group Conc.  & \checkmark &  &  $2.985\pm .057$ &  $0.431\pm .007$ & $3.781\pm .002$ & $7.699\pm .024$ & $0.583\pm .014$ \\
\midrule
\texttt{DMF} + Interleaved Conc. & \checkmark & \checkmark  & $3.041\pm{.047}$ & $0.428\pm{.006}$  & $3.789\pm .003$ & $7.669\pm .037$ & $0.598\pm .015$ \\
\texttt{DMF} + Group Conc. & \checkmark & \checkmark & $3.392\pm{.059}$ & $0.423\pm.005$  & $3.795\pm.002$ & $7.689\pm .032$ & $0.626\pm .016$ \\
\bottomrule
\end{tabular*}
\end{table}

We first illustrate the interference intuitively with Figure~2 of the main paper, and then verify it with our experimental results. In the example of Figure~2, the actor \emph{attacks with a right-leg kick} and the reactor \emph{evades backward}. Each motion is smooth on its own. The two pose sequences, however, differ at every moment. Once concatenated, kicking poses and evading poses interrupt each other, and it hence becomes hard for the model to independently understand what a kick is and what an evasion is. Table~\ref{supp_tab:a1} presents the empirical evidence of this interference. Feeding the reactor motion $\mathbf{b}_{1:n-1}$ back to the partner-driven flow degrades FID from $1.977$ to around $2.98$, i.e., the reintroduced motion interferes with the modeling of the extrinsic dynamics rather than contributing to it. We additionally expand the condition of the self-driven flow in the same way, so both flows condition on the motions of the two characters, and the degradation grows further, as FID worsens to $3.041$ and $3.392$.

\paragraph{Summary.} The four reasons explain why $\varepsilon$ stays small in
practice. The self-driven flow distills most of what the history implies, and
the actor stream backs up much of the rest, so the information that escapes
both conditions is thin (Reasons~1 and~3). The correction-style supervision further trains the partner-driven flow to tolerate the imperfection of $\mathbf{h}_n$ and to correct what it still misses (Reason~2). Re-introducing the reactor history brings no remedy either,
since once mixed, the motions of the actor and the reactor interfere more than
they contribute (Reason~4). \textbf{In this sense, Assumption~1 serves as a mild working premise: even where it fails to hold exactly, Proposition~2 bounds the resulting deviation by $\varepsilon$, the four reasons above keep $\varepsilon$ small, and the results in the main paper confirm that the decomposition preserves generation quality while earning a real gain in efficiency.}

\section{Justification of the Efficiency Improvement}\label{sec:proofs-efficiency}
In this section, we explain the efficiency improvement of our \texttt{DMF} over
the baseline ARMFlow \cite{ARMFlow}. The derivation builds on the following
shared conditions. Both models autoregressively generate the $N$ latent frames of a reaction motion. For each frame, both run the same two kinds of learnable modules, namely context encoders over the current prefix and MLP heads that predict mean velocity. Both models are based on one-step MeanFlow \cite{MeanFlow}. The
analysis covers one network forward per frame and excludes the components
shared by both models, such as the motion VAE, the text encoder, and the
guidance configuration. Throughout the derivation, all costs are the totals
for generating one full reaction over the rollout, and $D$ denotes the
encoder width of our model. The symbols used in this section are summarized
in Table~\ref{tab:notation-efficiency}.

\begin{table}[!t]
\centering
\small
\renewcommand{\arraystretch}{1.14}
\caption{Main notations used in the efficiency derivation.}
\begin{tabular*}{\linewidth}{@{\extracolsep{\fill}}l p{0.84\linewidth}@{}}
\toprule

\textbf{Symbol} & \textbf{Meaning} \\
\midrule
$N$ & The total number of latent frames in one reaction, i.e., the rollout length. \\
$D$ & The encoder width of our \texttt{DMF}. \\
$L_{A}$ & The layer number of the ARMFlow encoder. \\
$L_{\texttt{D}}$ & The total layer number of the two \texttt{DMF} encoders. \\
$C_{A}$ & The rollout costs of the ARMFlow encoder. \\
$C_{\texttt{D}}$ & The rollout costs of our \texttt{DMF} encoders. \\
$S_{1}$ & The rollout sum $\sum_{i=1}^{N}i=\Theta(N^{2})$, where $i$ indexes the generated frames. \\
$S_{2}$ & The rollout sum $\sum_{i=1}^{N}i^{2}=\Theta(N^{3})$, where $i$ indexes the generated frames. \\
$a$, $b$ & The constants of the per-token projections and the attention, fixed by the layer design and identical for both models. \\
$\mathcal{T}(n,d)$ & The cost of one Transformer layer of width $d$ over $n$ input tokens. \\
$\mathcal{C}_{\mathrm{enc}}(\ell,d)$ & The rollout cost of an encoder with $\ell$ layers and width $d$. \\

\bottomrule
\end{tabular*}

\label{tab:notation-efficiency}
\end{table}

\paragraph{Cost of one Transformer layer.} An attention block of width $d$
over $n$ tokens costs
\begin{equation}
T(n,d)=a\,nd^{2}+b\,n^{2}d,
\label{eq:layer}
\end{equation}
where the first term collects the per-token linear maps (QKV, output
projection, and FFN), the second term is the attention, and $a$, $b$ are
constants fixed by the layer design and identical for both models. For the
details of the two terms, we refer readers to
\cite{choromanskirethinking,dao2022flashattention}.

\paragraph{Context encoder.} Both models encode the context in the same way, where generating frame $i$ takes the length-$i$ prefix as the input, so an encoder of $\ell$ layers and width $d$ costs $\ell\sum_{i=1}^{N}T(i,d)$ over the rollout. Both models are charged under the same accounting, so the comparison below stays term by term, and the accounting choice rescales the corresponding terms of both models equally without affecting the conclusion. With $S_{1}=\sum_{i=1}^{N}i$ and
$S_{2}=\sum_{i=1}^{N}i^{2}$, we have
\begin{equation}
\mathcal{C}_{\mathrm{enc}}(\ell,d)=\ell\left(a\,d^{2}S_{1}+b\,dS_{2}\right).
\label{eq:enc}
\end{equation}
Our \texttt{DMF} splits the modeling into two flows, so it runs two encoders
at width $D$, one over the reaction prefix and one over the action prefix.
The split is the source of the efficiency gain, since each flow carries about half of the tokens that a joint model must carry at the same step. Let $L_{\texttt{D}}$ denote
the total layer number of the two encoders. Substituting into
Eq~\eqref{eq:enc} gives
\begin{equation}
C_{\texttt{D}}=L_{\texttt{D}}\left(a\,D^{2}S_{1}+b\,DS_{2}\right).
\label{eq:CD}
\end{equation}
\looseness=-1 The split of the $L_{\texttt{D}}$ layers between the two flows leaves
$C_{\texttt{D}}$ unchanged, since both encoders share the same width and
prefix length. ARMFlow instead models the interleaved action-reaction
sequence with one joint encoder of $L_{A}$ layers. Such a joint encoder must
carry the information of both characters through every layer, either along
the feature dimension or along the time axis, and we analyze the cost of the
two options below.

\paragraph{Scenario 1 (fusing along the feature dimension).} ARMFlow actually adopts a trick to handle the interleaved sequence, concatenating each action frame
with its paired reaction frame in the feature dimension. The concatenation
keeps the prefix length at $i$; to preserve the per-character capacity, the
encoder width grows to $2D$, so Eq~\eqref{eq:enc} gives
\begin{equation}
C^{(1)}_{A}=L_{A}\left(4a\,D^{2}S_{1}+2b\,DS_{2}\right).
\label{eq:CA1}
\end{equation}

\paragraph{Scenario 2 (interleaving along the time axis).} Assume that the
joint encoder instead keeps the width at $D$ and combine the two characters' motions along the time axis, so the prefix at step $i$ contains the interleaved
$2i$ tokens of both characters.
Each layer at step $i$ hence costs $T(2i,D)=2a\,iD^{2}+4b\,i^{2}D$, and
summing over the $N$ steps gives
\begin{equation}
C^{(2)}_{A}=L_{A}\left(2a\,D^{2}S_{1}+4b\,DS_{2}\right).
\label{eq:CA2}
\end{equation}

\paragraph{MLP head.}\looseness=-1  Each MLP head processes a single token per frame, and its
per-frame cost scales quadratically with the width of its input features.
Let $H_{\texttt{D}}$ denote the rollout total of the two width-$D$ heads of
our \texttt{DMF}, and let $H^{(1)}_{A}$ and $H^{(2)}_{A}$ denote the rollout
total of the ARMFlow head, which reads the width-$2D$ features in
Scenario~1 and the width-$D$ features in Scenario~2. Writing $h$ for the
rollout total of one width-$D$ head, we have $H_{\texttt{D}}=2h$,
$H^{(1)}_{A}=4h$, and $H^{(2)}_{A}=h$.

\paragraph{Term-by-term comparison.}\looseness=-1  We compare the total costs at matched
depth ($L_{A}=L_{\texttt{D}}$). For the encoders, every term of
Eqs~\eqref{eq:CA1} and~\eqref{eq:CA2} is at least twice its counterpart in
Eq~\eqref{eq:CD}: fusing along the feature dimension inflates the projection
term quadratically in the width, and interleaving along the time axis
inflates the attention term quadratically in the length. For the heads,
Scenario~1 pays twice our total ($H^{(1)}_{A}=2H_{\texttt{D}}$), so the
dominance extends to every term of the total cost and
$C^{(1)}_{A}+H^{(1)}_{A}\ge 2\,(C_{\texttt{D}}+H_{\texttt{D}})$. In
Scenario~2, the single joint head is cheaper than our two heads by the fixed
amount $h$; this is the only term on which the joint design saves, and it is
marginal, as the computational cost of a single MLP head takes only a small share of the total cost in both models. Consequently, $C^{(2)}_{A}+H^{(2)}_{A}-\big(C_{\texttt{D}}+H_{\texttt{D}}\big)\ge C_{\texttt{D}}-h$, so the joint model remains more expensive as long as one encoder costs more than one head, which holds by a wide margin in practice.
Carrying both characters through every layer hence always costs more,
whichever axis absorbs it, and the advantage of our \texttt{DMF} is
structural rather than numerical. 

\setlength{\parskip}{2.5pt plus .5pt minus .5pt}
\section{Additional Results}\label{app:results}

\subsection{The Asymmetric Influence of Extrinsic Dynamics}\label{app:asymmetry}
\begin{figure}[H]
\centering
\includegraphics[width=0.68\linewidth]{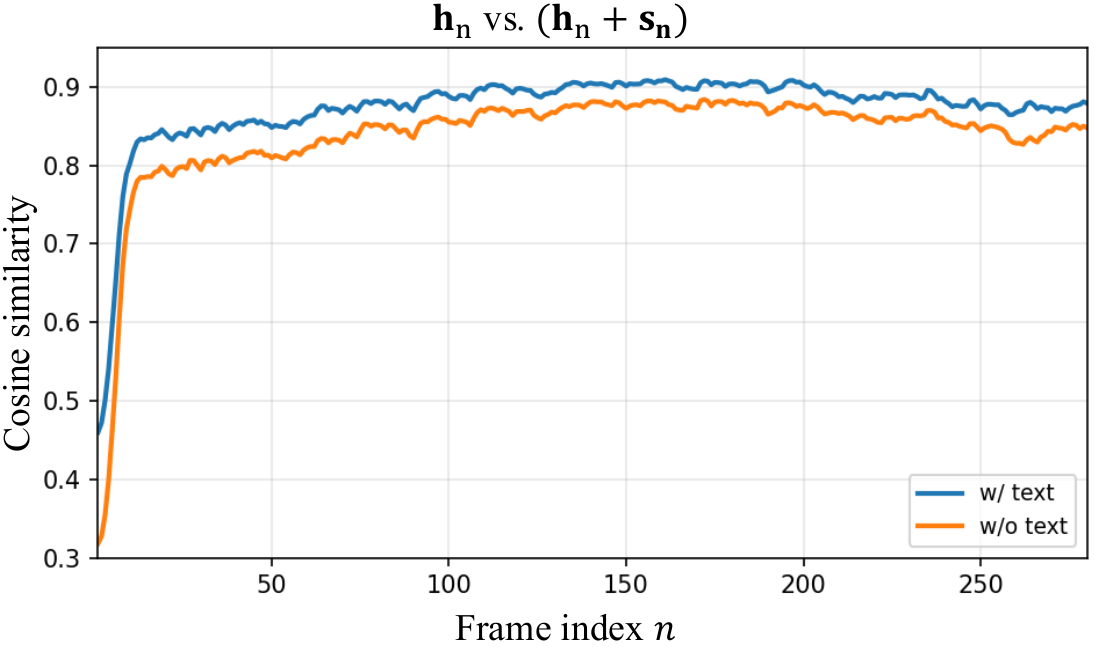}  %
    \caption{\textbf{Analysis of the influence of the partner-driven flow.} At every step $n$ of the autoregressive rollout, once the $n$-th reaction frame is generated, we compute the cosine similarity between the frame generated by the self-driven flow alone (i.e., $\mathbf{h}_{n}$) and the frame generated by both flows (i.e., $\mathbf{h}_{n}+\mathbf{s}_{n}$), averaged over the InterHuman test set. The similarity is low at the early steps, then rises quickly and saturates at a high level, which means that the partner-driven flow reshapes the base motion most when the reaction history is short and adds little as the history builds up. }
    \label{supp_fig:A2}
\end{figure}

We analyze the influence of the partner-driven flow on the generation process by measuring the similarity between $\mathbf{h}_{n}$ and $\mathbf{h}_{n}+\mathbf{s}_{n}$ at every step of the rollout. As shown in Figure~\ref{supp_fig:A2}, the influence is asymmetric over time. At the early steps, the similarity is low, which means that the partner-driven flow reshapes the base motion heavily. This is reasonable, since a short reaction history carries little information, and the actor's motion serves as the main evidence for generation. As $n$ grows, the similarity rises quickly and saturates at a high level, so the per-frame correction becomes small. The saturation does not mean that the extrinsic dynamics turn completely useless. Rather, it shows that the reshaping applied by the partner-driven flow keeps shrinking, since a high similarity between $\mathbf{h}_{n}$ and $\mathbf{h}_{n}+\mathbf{s}_{n}$ leaves only a small correction on the base motion. Since every past reaction frame was generated in response to the action, a long history has already absorbed the influence of the partner, and the base motion alone lands close to the full motion. The trend holds both with and without the text condition, so the observation does not hinge on the text.

\begin{figure}[!htbp]
    \centering

    \makebox[\linewidth][c]{\includegraphics[width=0.89\linewidth,height=.95\textheight,keepaspectratio]{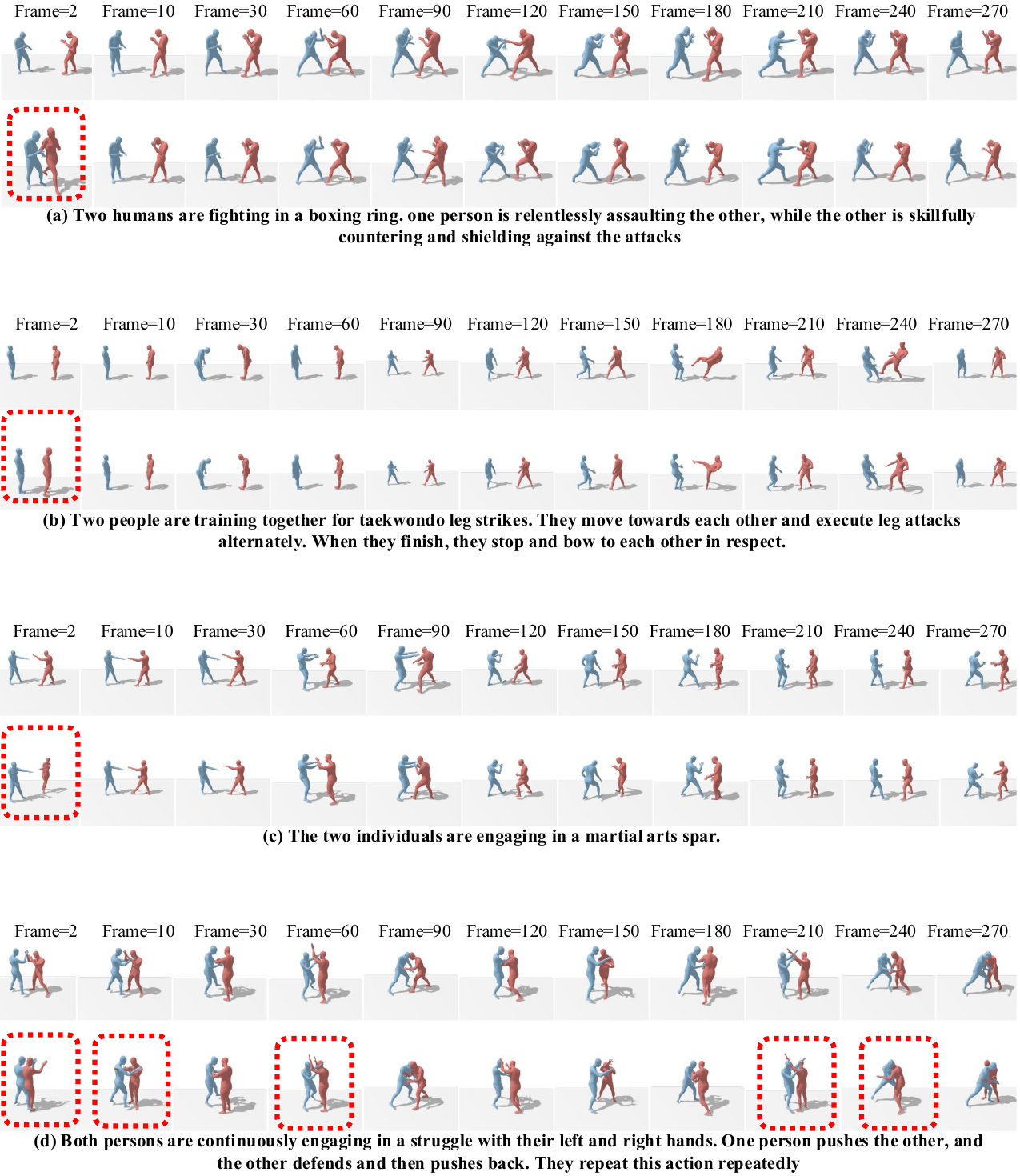}}  %
    \caption{\textbf{Qualitative analysis of the influence of the partner-driven flow.} At every step $n$ of the autoregressive rollout, we visualize the reaction frame generated by the self-driven flow alone (i.e., $\mathbf{h}_{n}$, the bottom row of each example) and the frame generated by both flows (i.e., $\mathbf{h}_{n}+\mathbf{s}_{n}$, the top row). The sentence below each example is its textual description.}
    \label{supp_fig:A1}
\end{figure}

In Figure \ref{supp_fig:A1}, we also provide qualitative analysis for results generated by $\mathbf{h}_{n}$ and $\mathbf{h}_{n}+\mathbf{s}_{n}$, respectively. At the early frames, generating with $\mathbf{h}_{n}$ alone clearly degrades the reaction quality, as the red boxes show, since the short history offers the base motion little evidence about the interaction. At the later frames, the two rows become almost identical, so dropping the partner-driven flow costs far less. The last example adds a useful nuance. Its two persons keep pushing against each other through the whole sequence, and red boxes reappear at the late frames, which means that the partner-driven flow still improves the late reactions when the interaction stays intense. In such intense scenarios, the actor keeps performing new actions that the reaction history cannot foresee, so the correction from the partner remains necessary throughout the rollout. In summary, once reaction history becomes sufficient, the self-driven flow alone can produce plausible reaction motion, while adding the partner-driven flow better ensures the quality of generated reactions especially in intense interaction.

\subsection{Extended Version of Table~4}\label{app:extended-table}
Due to the space limit, Table~4 in the main paper reports only part of the ablation results. Table~\ref{supp_tab:4_extend} presents the extended version, where we report all the evaluation metrics together with their 95\% confidence intervals over 20 repeated evaluations. The ground truth is also included as a reference. The extended results follow the same trends as those discussed in the main paper, and the confidence intervals show that the reported gaps are stable across repeated runs.

\begin{table}[H]
\centering
\caption{\textbf{Extended version of Table 4 in the main paper.} ``$\mathbf{h}$-blind Ex'' indicates that the partner-driven flow no longer conditions on the base motion, and ``Text-blind In'' means that text is removed from the self-driven flow's condition. In ``Interleaved Conc.'' and ``Group Conc.'', both flows condition on the two characters' past motions, concatenated in interleaved and grouped order, respectively.}
\label{supp_tab:4_extend}
\setlength{\tabcolsep}{2.49pt}
\renewcommand{\arraystretch}{1.21}
\fontsize{8.4}{10.2}\selectfont
\medmuskip=0mu
\begin{tabular*}{\linewidth}{@{\extracolsep{\fill}}lccccccc@{}}
\toprule
\textbf{Experiment} & \mbox{\textbf{FID}\kern0.85pt{\fontsize{9}{10}\selectfont$\scriptstyle\downarrow$}} & \mbox{\textbf{R-Prec@1}\kern0.85pt{\fontsize{9}{10}\selectfont$\scriptstyle\uparrow$}} & \mbox{\textbf{R-Prec@2}\kern0.85pt{\fontsize{9}{10}\selectfont$\scriptstyle\uparrow$}} & \mbox{\textbf{R-Prec@3}\kern0.85pt{\fontsize{9}{10}\selectfont$\scriptstyle\uparrow$}} & \mbox{\textbf{MM Dist}\kern0.85pt{\fontsize{9}{10}\selectfont$\scriptstyle\downarrow$}} & \mbox{\textbf{Diversity}\kern0.85pt{\fontsize{9}{10}\selectfont$\scriptstyle\to$}} & \mbox{\textbf{MModality}\kern0.85pt{\fontsize{9}{10}\selectfont$\scriptstyle\uparrow$}} \\
\midrule
Ground Truth  & $0.273\pm.007$ & $0.452\pm.008$ & $0.610\pm.009$ & $0.701\pm.008$ & $3.755\pm.008$ & $7.948\pm.064$ & -- \\
\midrule
\rowcolor{DMFRow} \texttt{DMF} & $1.977\pm.051$ & $0.443\pm.006$ & $0.607\pm.004$ & $0.702\pm.006$ & $3.781\pm.002$ & $7.729\pm.029$ & $0.450\pm.010$ \\
\midrule
$\mathbf{h}$-blind Ex & $5.176\pm .096$ & $0.346\pm .004$ & $0.508\pm .004$ & $0.595\pm .005$ & $3.824\pm .001$ & $7.622\pm .032$ & $1.077\pm .027$ \\
Text-blind In & $1.958\pm .047$ & $0.441\pm .006$ & $0.598\pm .006$ & $0.698\pm .006$ & $3.784\pm .001$ & $7.704\pm .020$ & $0.438\pm .013$ \\
\midrule
Interleaved Conc. & $3.041\pm.047 $ & $0.428\pm.006$ & $0.605\pm .004$ & $0.686\pm .004$ &  $3.789\pm .003$ & $7.669\pm .037$ & $0.598\pm .015$ \\
Group Conc. & $3.392\pm.059$ & $0.423\pm.005$ & $0.601\pm .004$ & $0.683\pm .003$ & $3.795\pm.002$ & $7.689\pm .032$ & $0.626\pm .016$ \\
\bottomrule
\end{tabular*}
\end{table}

\subsection{Ablating Text and Actor Motion}
\label{sec:text_actor_ablation}
\begin{wraptable}{R}{0.45\linewidth}
\DMFwrapcaptiontype{table}
\caption{\textbf{Text and actor motion ablations on InterHuman.} ``CSR'' denotes contact success ratio, and ``PS'' denotes penetration score.}
\centering
\small
\setlength{\tabcolsep}{3pt}
\begin{tabular}{@{}lrrr@{}}
\toprule
Condition & FID$\downarrow$ & CSR$\uparrow$ & PS$\downarrow$ \\
\midrule
DMF                        & 1.977 & 0.78 & 0.06 \\
No text in either flow     & 2.0   & 0.77 & 0.06 \\
Fixed text  & 2.1   & 0.76 & 0.06 \\
Randomly mismatched text   & 2.0   & 0.77 & 0.06 \\
No actor motion, text kept & 6.2   & 0.52 & 0.19 \\
\bottomrule
\end{tabular}
\label{tab:text_actor_ablation}
\end{wraptable}
We evaluate how text and observed actor motion contribute to the quality of reaction generation on InterHuman. Table~\ref{tab:text_actor_ablation} compares the full model with four variants. Three retain the actor motion and change the text supplied to both flows: we remove the text, replace it with the fixed prompt ``two person interact'', or provide a randomly mismatched description. The fourth removes the actor motion while retaining the original text in both flows. Across the three text ablations, FID ranges from 2.0 to 2.1, compared with 1.977 for the full model. Removing actor motion while retaining text raises FID to 6.2 and reduces contact success from 0.78 to 0.52, indicating that observed actor motion plays a more important role than textual description in producing high-quality 3D human reaction motion.

\subsection{Additional Ablation of the Dual-Dynamics Modeling}\label{app:additional-ablation}
\begin{figure}[H]
\centering
\includegraphics[width=0.8\linewidth]{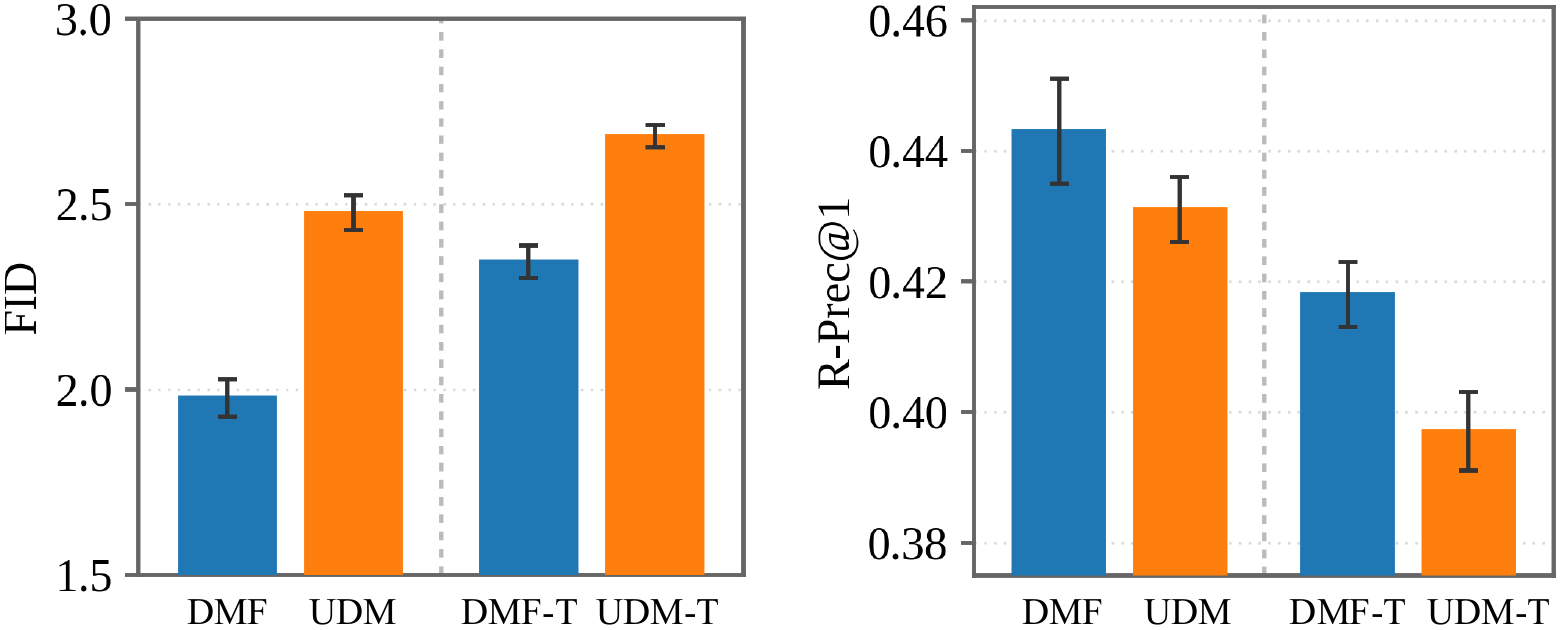}  %
    \caption{\textbf{Dual-dynamics versus uni-dynamics modeling.} ``UDM'' denotes the uni-dynamics variant, which encodes the actor and the reactor motions in a decoupled way as our \texttt{DMF} does, but models $p(\mathbf{b}_n\mid\mathbf{b}_{1:n-1},\mathbf{a}_{1:n})$ directly with a single velocity MLP as in Eq~(4) of the main paper, without modeling the intrinsic dynamics and the extrinsic dynamics separately. Error bars denote the 95\% confidence intervals over $20$ repeated evaluations. Dual-dynamics modeling outperforms the uni-dynamics modeling at both the default and the tiny size (``-T''), which demonstrates its effectiveness. }
    \label{supp_fig:CLD}
\end{figure}

The core component of our \texttt{DMF} is the dual-dynamics modeling, which decomposes reaction generation into $\mathbf{h}_n\!\sim\!p(\mathbf{b}_n\mid\mathbf{b}_{1:n-1})$ and $\mathbf{s}_n\!\sim\!p(\mathbf{b}_n-\mathbf{h}_n\mid\mathbf{h}_n,\mathbf{a}_{1:n})$, and models them with the self-driven flow and the partner-driven flow, respectively. The former captures the intrinsic dynamics of the reactor’s own motion, while the latter accounts for the extrinsic dynamics induced by the actor’s motion. To ablate this dual-dynamics modeling design, we build a Uni-Dynamics Modeling variant (UDM), which keeps the same encoders that encode the actor and the reactor motions in a decoupled way, but models $p(\mathbf{b}_n\mid\mathbf{b}_{1:n-1},\mathbf{a}_{1:n})$ directly with a single flow as in Eq~(4) of the main paper, which conditions on both the encoded contexts of the actor and reactor. UDM therefore decouples the context encoding, while it does not model the intrinsic and extrinsic dynamics in a divide-and-conquer way. As shown in Figure~\ref{supp_fig:CLD}, removing the dual-dynamics modeling leads to a clear drop in performance. For example, the FID rises from around $2.0$ to around $2.5$ at the default size, and from around $2.35$ to around $2.7$ at the tiny size, while the R-Prec@1 drops in both cases as well. We attribute the gains of our \texttt{DMF} to its decoupled modeling design, which gives the two flows distinct supervision signals so that each can exploit the corresponding information more effectively. The self-driven flow is trained to predict the next reaction frame from the reactor's own motion history, encouraging it to capture the temporal dependencies across motion frames. The partner-driven flow is trained on the residual between the observed reaction and the predicted base motion, guiding it to identify cues in the actor's motion that indicate how to adjust the motion predicted from the reactor's intrinsic dynamics. These results consistently demonstrate the effectiveness of our approach.

\begin{figure}[H]
    \centering
    \includegraphics[width=0.98\linewidth]{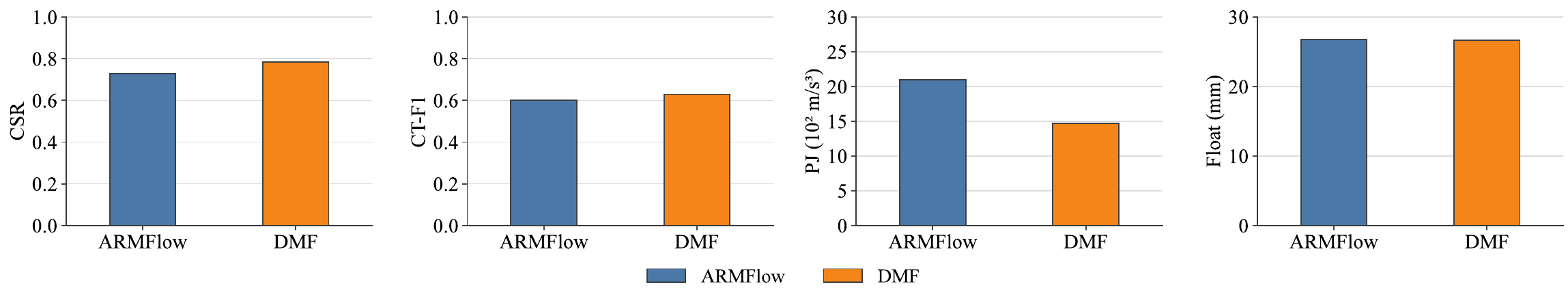}  %
    \caption{\textbf{We compare ARMFlow and \texttt{DMF} on four physical metrics}—Contact Success Ratio (CSR), Contact Timing F1 (CT-F1), Peak Jerk (PJ), and Floating (Float). Higher is better for CSR and CT-F1, which evaluate contact occurrence at the sequence level and contact timing at the frame level, respectively. Lower is better for PJ and Float, indicating less abrupt changes in joint acceleration or a smaller height above the ground.}
    \label{supp_fig:physical}
\end{figure}

\subsection{\blue{Evaluation with Physical Metrics}}\label{app:physical-metrics}
We also evaluate Contact Success Ratio (CSR), Floating (Float), Contact Timing F1 (CT-F1), and Peak Jerk (PJ). For speeding up experiments, we average the results over 5 trials in this part. As shown in Figure~\ref{supp_fig:physical}, \texttt{DMF} raises CSR from $0.729$ to $0.784$ and CT-F1 from $0.600$ to $0.629$ compared with ARMFlow. These gains indicate that \texttt{DMF} recovers more of the intended contacts and reproduces their timing more accurately. It also reduces PJ from $20.95$ to $14.74$ in units of $10^2\,\mathrm{m/s^3}$, indicating less abrupt motion. For Float, our \texttt{DMF} has a slightly lower value than ARMFlow.

\Needspace{13\baselineskip}
\subsection{Evaluation on Contact-Rich Interactions}
\label{sec:persistent_contact}
\begin{wraptable}{R}{0.38\linewidth}
\DMFwrapcaptiontype{table}
\caption{Results on the contact-rich subset of InterHuman. ``GT'' denotes ground truth, ``R@1'' denotes top-1 R-Precision, ``PS'' denotes penetration, and ``CSR'' denotes contact success ratio.}
\centering
\small
\setlength{\tabcolsep}{2.5pt}
\begin{tabular}{@{}lrrrr@{}}
\toprule
Method & FID$\downarrow$ & R@1$\uparrow$ & PS$\downarrow$ & CSR$\uparrow$ \\
\midrule
GT      & 0.3  & 0.35 & 0.17 & 1.0  \\
ARMFlow & 6.0  & 0.34 & 0.15 & 0.85 \\
DMF     & 5.4  & 0.36 & 0.16 & 0.91 \\
w/o In  & 6.3  & 0.32 & 0.20 & 0.82 \\
w/o Ex  & 14.1 & 0.28 & 0.22 & 0.76 \\
\bottomrule
\end{tabular}
\label{tab:persistent_contact}
\end{wraptable}
We select 279 sequences from the InterHuman test set that depict dancing, dragging, pulling, tugging, wrestling, grappling, or contain actor--reactor contact in more than 50\% of their frames. Table~\ref{tab:persistent_contact} compares \texttt{DMF} with ARMFlow and two variants removing either the self-driven flow (``w/o In'') or the partner-driven flow (``w/o Ex''). On this subset, \texttt{DMF} achieves a lower FID than ARMFlow (5.4 vs.\ 6.0) and a higher contact success ratio (0.91 vs.\ 0.85). Removing the self-driven flow raises FID to 6.3 and lowers CSR to 0.82. Removing the partner-driven flow has a larger effect on both metrics, raising FID to 14.1 and lowering CSR to 0.76.

\subsection{Additional Qualitative Results}\label{app:qualitative}

In this section, we present more qualitative results of our \texttt{DMF} in Figures~\ref{supp_fig:E1}, \ref{supp_fig:E2}, \ref{supp_fig:Ex3}, and \ref{supp_fig:Ex4}. For each case in these figures, the upper row presents the ground truth, and the lower row presents the reaction generated by our method under the same actor motion. Across the cases, the generated reactions stay close to the ground truth and respond to the actor in a natural and correct way, which shows that our \texttt{DMF} can produce faithful and responsive reactions across diverse interaction scenarios.

\section{User Study}\label{app:user-study}

\begin{wrapfigure}{R}{0.3\linewidth}
\DMFwrapcaptiontype{figure}
    \centering
    \includegraphics[width=.76\linewidth]{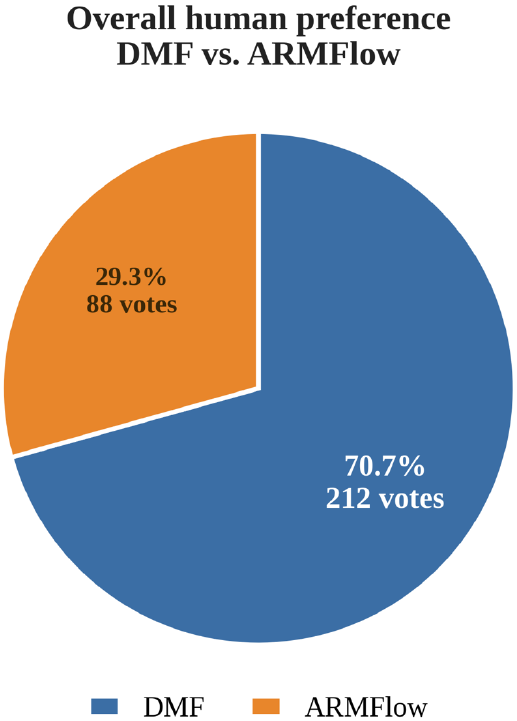}  %
    \caption{\textbf{User study.} The pie chart of the votes collected from twenty participants.}
    \label{supp_fig:user_study}
\end{wrapfigure}
We also conduct a user study to examine whether the improvements are perceptible to human viewers. Twenty participants take part in the study, and each of them evaluates 15 reaction-generation cases. In each case, the reactions generated by our \texttt{DMF} and by ARMFlow are rendered under the same actor motion, with the method names hidden and the display order shuffled, and the participant chooses the preferred one. As shown in Figure~\ref{supp_fig:user_study}, our \texttt{DMF} receives 70.7\% of all pairwise votes (212 of 300). The preference also holds in most individual cases, where \texttt{DMF} wins 12 of the 15 cases, ties in 2, and loses in 1. These results suggest that the quantitative improvements are also perceptible to human viewers, as the generated reactions tend to look more natural and plausible. We show all the fifteen cases of the questionnaire in  Figures~\ref{supp_fig:ques1} to \ref{supp_fig:ques5}.

\Needspace{8\baselineskip}
\section{Pseudocode}\label{app:pseudocode}

Algorithm~\ref{alg:joint} summarizes one training iteration of our \texttt{DMF}. Given an actor sequence $\mathbf{a}_{1:N}$ and the paired reactor sequence $\mathbf{b}_{1:N}$, we traverse the $N$ reactor frames autoregressively. At frame $n$, we first bootstrap the reactor history, where each past frame in $\mathbf{b}_{1:n-1}$ is replaced by the model's own prediction with the bootstrapping scheme, yielding $\hat{\mathbf{b}}_{1:n-1}$ and exposing the network to its rollout distribution rather than to ground-truth context only. The self-driven flow then produces a base motion $\mathbf{h}_n$ from noise conditioned on $\hat{\mathbf{b}}_{1:n-1}$ (Eq~(8)) and is trained by the MeanFlow loss $L_1$ (Eq~(11)). Before entering the second stage, $\mathbf{h}_n$ is detached ($\mathrm{sg}(\cdot)$), so no gradient from the partner-driven flow flows back into the self-driven flow and the two stages stay decoupled. The partner-driven flow then takes the detached $\mathbf{h}_n$ and the actor $\mathbf{a}_{1:n}$ as conditions, and uses the residual $\mathbf{s}_n=\mathbf{b}_n-\mathbf{h}_n$ as its training supervision (Eq~(5)), optimized by $L_2$ (Eq~(13)). Here $(r,t)$ is the sampled MeanFlow time pair, while the base and residual samples use the one-step schedule $(r,t)\!=\!(0,1)$. Crucially, the two flows are still optimized jointly by $\nabla(L_1+L_2)$. Note that the algorithm is written in the autoregressive form only for clarity. In the actual training, we follow the common practice of autoregressive models and process all $N$ frames in parallel under a causal attention mask, which keeps the supervision at each frame unchanged while accelerating training.

\begin{algorithm}[!htbp]
\caption{The pseudocode of our \texttt{DMF}.}
\label{alg:joint}
\begin{algorithmic}[1]
\REQUIRE actor motion $\mathbf{a}_{1:N}$, reactor motion
         $\mathbf{b}_{1:N}$
\STATE $L_1\leftarrow 0$,\ $L_2\leftarrow 0$
\FOR{$n=1$ to $N$}
  \STATE \textbf{// Self-driven flow}
         \hfill\COMMENT{main paper: Eqs~(8),~(10),~(11)}
  \STATE $\hat{\mathbf{b}}_{1:n-1}\leftarrow
         \mathrm{Bootstrap}(\mathbf{b}_{1:n-1})$
  \STATE sample $\epsilon_1'\!\sim\!\mathcal{N}(\mathbf{0},\mathbf{I})$
  \STATE $\mathbf{h}_n\leftarrow\mathrm{sg}\big(\epsilon_1'-
         u_{\theta_1}(\epsilon_1',0,1\mid\hat{\mathbf{b}}_{1:n-1})\big)$
  \STATE sample $\epsilon_1\!\sim\!\mathcal{N}(\mathbf{0},\mathbf{I})$,
         $(r,t)$;\ $\mathbf{h}_n^t\leftarrow(1-t)\mathbf{b}_n+t\epsilon_1$
  \STATE $L_1\mathrel{+{=}}\|u_{\theta_1}(\mathbf{h}_n^t,r,t\mid
         \hat{\mathbf{b}}_{1:n-1})-\mathrm{sg}(u_1^{\mathrm{tgt}})\|^2$
  \STATE \textbf{// Partner-driven flow}
         \hfill\COMMENT{main paper: Eqs~(5),~(12),~(13)}
  \STATE $\mathbf{s}_n\leftarrow\mathbf{b}_n-\mathbf{h}_n$
  \STATE sample
         $\epsilon_2\!\sim\!\mathcal{N}(\mathbf{0},\mathbf{I})$, $(r,t)$
  \STATE $\mathbf{s}_n^t\leftarrow(1-t)\mathbf{s}_n+t\epsilon_2$
  \STATE $L_2\mathrel{+{=}}\|u_{\theta_2}(\mathbf{s}_n^t,r,t\mid\mathbf{h}_n,
         \mathbf{a}_{1:n})-\mathrm{sg}(u_2^{\mathrm{tgt}})\|^2$
\ENDFOR
\STATE update $\theta_1,\theta_2$ by $\nabla(L_1+L_2)$
       \hfill\COMMENT{joint optimization}
\end{algorithmic}
\end{algorithm}

\setlength{\parskip}{6.0pt plus .5pt minus .5pt}
\section{Evaluation Metrics}\label{app:metrics}
We report results averaged over $20$ trials, along with the corresponding $95\%$ confidence intervals. The evaluation metrics used in our work are introduced below.

\paragraph{Fréchet Inception Distance (FID).}
FID measures how far the generated motions are from the real ones in feature
space. We fit a Gaussian to each feature set and compute the distance between
the two Gaussians $\mathcal{N}(\boldsymbol{\mu},\boldsymbol{\Sigma})$ and
$\mathcal{N}(\boldsymbol{\mu}',\boldsymbol{\Sigma}')$:
\begin{equation}
\begin{aligned}
d_F^{2} = {}  \|\boldsymbol{\mu}-\boldsymbol{\mu}'\|^{2} + \operatorname{Tr}\!\Big(\boldsymbol{\Sigma}+\boldsymbol{\Sigma}'
  -2\big(\boldsymbol{\Sigma}\boldsymbol{\Sigma}'\big)^{1/2}\Big),
\end{aligned}
\end{equation}
where $\boldsymbol{\mu}$ and $\boldsymbol{\Sigma}$ come from the generated
features, and $\boldsymbol{\mu}'$ and $\boldsymbol{\Sigma}'$ from the ground
truth. A lower score means the two distributions are closer, so the motions are
more realistic. We do not compare raw motion. Each sequence first passes
through a motion encoder that is pre-trained with a contrastive motion--text
objective and returns one global feature. On InterHuman~\cite{interhuman} we use the encoder
released with the dataset. On InterX \cite{interx} we use its own pre-trained encoder.

\paragraph{Diversity.}
Diversity measures how much the generated motions vary over the whole test set.
We split them into two random subsets of size $S_d$ and write their features as
$\{\mathbf{f}_i\}$ and $\{\mathbf{f}'_i\}$. The score is the mean distance
between paired samples:
\begin{equation}
\mathrm{Div} = \frac{1}{S_d}\sum_{i=1}^{S_d}\|\mathbf{f}_i-\mathbf{f}'_i\|.
\end{equation}
A good model should match the diversity of the ground truth, rather than exceed
it or fall short of it.

\paragraph{Multimodality.}
Multimodality is the per-condition version of Diversity. Here we fix one
condition and check how much the motions generated from it differ. For each of
the $C$ conditions, we draw two subsets of size $S_l$ and average the paired
distances:
\begin{equation}
\mathrm{MModality} = \frac{1}{C\,S_l}
\sum_{c=1}^{C}\sum_{i=1}^{S_l}\|\mathbf{f}_{c,i}-\mathbf{f}'_{c,i}\|.
\end{equation}
A higher score means the model produces varied motions under the same
condition. This score should be read together with FID, since a model that
ignores the condition can also score high.

\paragraph{Multimodal Distance (MM Dist).}
This score checks how well a motion matches its text prompt. For every sample
we take the motion feature $\mathbf{f}_{\mathbf{M}}$ and the text feature
$\mathbf{f}_{\mathbf{T}}$, then average their distance over all $n$ pairs:
\begin{equation}
\mathrm{MM Dist} = \frac{1}{n}\sum_{i=1}^{n}
\|\mathbf{f}_{\mathbf{T},i}-\mathbf{f}_{\mathbf{M},i}\|.
\end{equation}
Text features come from the text branch of the same pre-trained
evaluator \cite{HumanML3D}. A smaller value means the motion follows the text more closely.

\paragraph{Contact Success Ratio.} Contact Success Ratio (CSR) is employed in our work, which measures whether the generated reaction reproduces the physical contact present in the ground truth. Two people are said to be in contact in a sequence if their minimum inter-personal joint distance falls below a threshold at any frame. We denote this by an indicator $c(\cdot)$, which equals one when the sequence contains contact and zero otherwise, and write $x_i$ and $\hat{x}_i$ for the $i$-th ground-truth and generated interaction. CSR is the fraction of ground-truth-contact sequences for which the generated interaction also achieves contact,
\begin{equation}
    \mathrm{CSR} = \frac{\sum_{i=1}^{N} c(\hat{x}_i)\, c(x_i)}{\sum_{i=1}^{N} c(x_i)},
\end{equation}
where $N$ is the number of test sequences.

\paragraph{Penetration Score.} We employ Penetration Score (PS) to quantify body interpenetration between two people. We model each body joint as a sphere of fixed radius, and we compute the analytic sphere-sphere intersection volume for every pair of joints from opposing persons that overlap. We accumulate this volume, average it per frame, and report the mean over the test set in liters. A lower Penetration Score indicates fewer and shallower interpenetrations, and thus a more physically plausible interaction.

\paragraph{Floating score.} Floating score (Float) measures how far the body stays above the ground. A person in a standing or walking pose should keep at least one foot on the ground, so a body that hovers above the floor is physically implausible. At each frame, we take the height of the lowest body joint above the ground plane, and we average this height over all frames of the generated sequence. A lower value indicates less floating, i.e., a better-grounded body.

\paragraph{R-Precision.}
R-Precision, also called retrieval accuracy, tests whether a motion can find
its own caption. Following Guo et al. \cite{HumanML3D}, we pair each motion with $32$
captions: the correct one and $31$ random ones. We rank all captions by their
feature distance to the motion and record the rank of the correct one. We
report how often it falls in the top $1$, $2$, and $3$. Higher is better.

\paragraph{Efficiency.}
ARMFlow~\cite{ARMFlow} is built on top of a pre-trained motion VAE and a frozen CLIP text encoder. Our \texttt{DMF} follows the same setup. For a clear and fair comparison in efficiency, we therefore measure FLOPs and runtime only for the ARMFlow and \texttt{DMF} models themselves, leaving out the pre-trained VAE and the off-the-shelf CLIP.

\paragraph{Contact Timing F1.}
CSR only checks whether contact occurs in a sequence. Contact Timing F1 (CT-F1)
further checks whether it occurs at the right frames. At frame $t$ of the $i$-th test sequence, the two people
are in contact if their minimum inter-personal joint distance falls below a threshold $\tau$. We write this
indicator as $c_{i,t}\in\{0,1\}$ for the ground truth and $\hat{c}_{i,t}$ for the generated interaction, which
shares the same actor motion. Counting over all valid frames of all $N$ test sequences,
\begin{equation}
  \mathrm{TP}=\sum_{i=1}^{N}\sum_{t=1}^{L_i}\hat{c}_{i,t}\,c_{i,t},\quad
  \mathrm{FP}=\sum_{i=1}^{N}\sum_{t=1}^{L_i}\hat{c}_{i,t}\,(1-c_{i,t}),\quad
  \mathrm{FN}=\sum_{i=1}^{N}\sum_{t=1}^{L_i}(1-\hat{c}_{i,t})\,c_{i,t},
\end{equation}
where $L_i$ is the length of the $i$-th sequence, we compute the contact precision
$P=\mathrm{TP}/(\mathrm{TP}+\mathrm{FP})$, the contact recall $R=\mathrm{TP}/(\mathrm{TP}+\mathrm{FN})$, and
\begin{equation}
  \text{CT-F1}=\frac{2PR}{P+R}.
\end{equation}

\paragraph{Peak Jerk.}
Peak Jerk (PJ) measures the most abrupt change in the generated reaction. Jerk is the rate of change
of acceleration, and a large jerk shows up as a sudden jolt in the motion. We estimate the jerk of
every reactor joint from its positions over consecutive frames, and take the largest jerk magnitude
over all joints and frames as the peak jerk of a sequence. We average this peak over the test set. A lower PJ generally indicates fewer and less severe jolts, and thus better perceptual quality.

\Needspace{8\baselineskip}
\linespread{1.07}\selectfont
\section{Extended Discussion of Related Work}\label{app:related-work}
\subsection{3D Human Reaction Generation.}
3D human reaction generation has attracted growing interest alongside recent advances in text-to-motion generation~\cite{zhang2024motiondiffuse,chen2023executing,zhong2023attt2m,wang2023fg,guo2024momask,zhang2023generating,flooddiffusion,tevet2022human}. Reactions, however, must often be produced on the fly, which favors online inference over offline, full-sequence synthesis and makes efficiency as critical as quality. Existing methods usually fail to meet this requirement. Most of them offer limited support for few-step generation~\cite{CAMDM,ReGenNet,Human-X,R2R}, leaving quality and efficiency hard to balance, and some provide no explicit mechanism to suppress error accumulation during autoregressive rollout~\cite{CAMDM,ReGenNet}. ARMFlow~\cite{ARMFlow} addresses both issues by building on an autoregressive MeanFlow and training it with a bootstrapping scheme, which mitigates prediction drift by guiding the model to tolerate accumulated errors \cite{chen2024diffusion}. Our work goes one step beyond ARMFlow and recasts online reaction generation as dual-dynamics modeling. By modeling the intrinsic and extrinsic dynamics in a divide-and-conquer manner, \texttt{DMF} improves the trade-off between efficiency and quality.

\subsection{Difference from Cascaded and Residual Diffusion}
Our dual-dynamics scheme is related to cascaded and residual generation, but it is completely different in the task, the split, and the purpose. Cascaded diffusion \citep{ho2022cascaded} and residual denoising diffusion \citep{liu2024residual} target on addressing image generation and image restoration tasks, respectively. The former splits the generation target along the image resolution, generating a low-resolution sample first and then refining it stage by stage into a high-resolution one; the latter splits the diffusion process of one sample into a residual component that carries the deterministic direction from the degraded input to the clean version and a noise component that carries the randomness. Our \texttt{DMF} differs from them clearly. We do not refine an image from a low resolution to a high one, nor do we add a deterministic component that guides the model toward the clean target. We instead identify two distinct dynamics underlying online human reaction generation, the reactor's intrinsic dynamics and the extrinsic dynamics driven by the actor, and accordingly reformulate the task as a dual-dynamics modeling process, which helps the model reach a better trade-off between quality and efficiency by explicitly exploiting these two dynamics in a divide-and-conquer manner.

\section{Limitations and Future Work}\label{app:limitations}
Our work still has limitations. First, our \texttt{DMF} focuses on two-person interactions, where one reactor responds to one actor. We have not yet applied it to scenes involving more people. However, such an extension is natural, since each extra partner can be handled by an additional partner-driven flow. Second, we inherit the motion VAE and text encoder architecture from the baseline for a fair comparison, so the generation quality is partly bounded by these fixed components. Recent studies have shown that injecting semantic information into the motion VAE  and aligning the text encoder with the motion space can both lead to better motion generation \cite{li2025lamp,zhang2024kinmo}. Exploring these upgrades within our framework may bring further gains. We leave these directions for future work.

Beyond these limitations, we would like to highlight an advantage of our method. Text-to-motion data is far more abundant than two-person interaction data, since capturing a synchronized interaction is much harder than capturing a single person~\cite{ye2026remogen}. Our decomposition separates the actor condition from the other conditions, so the self-driven flow is partner-free and takes the same form as a single-person text-to-motion model. It can hence naturally reuse the rich knowledge in pretrained text-to-motion models, while the partner-driven flow only needs to learn the extrinsic correction from interaction data. In future work, we will study how to efficiently transfer the knowledge in text-to-motion data to reaction generation and use it to improve the quality of reaction motion.

\linespread{1}\selectfont
\clearpage
\begin{figure}[!tp]
    \centering
    \makebox[\linewidth][c]{\includegraphics[width=\dimexpr\paperwidth-2in\relax,height=\DMFSuppPlateHeight\textheight,keepaspectratio]{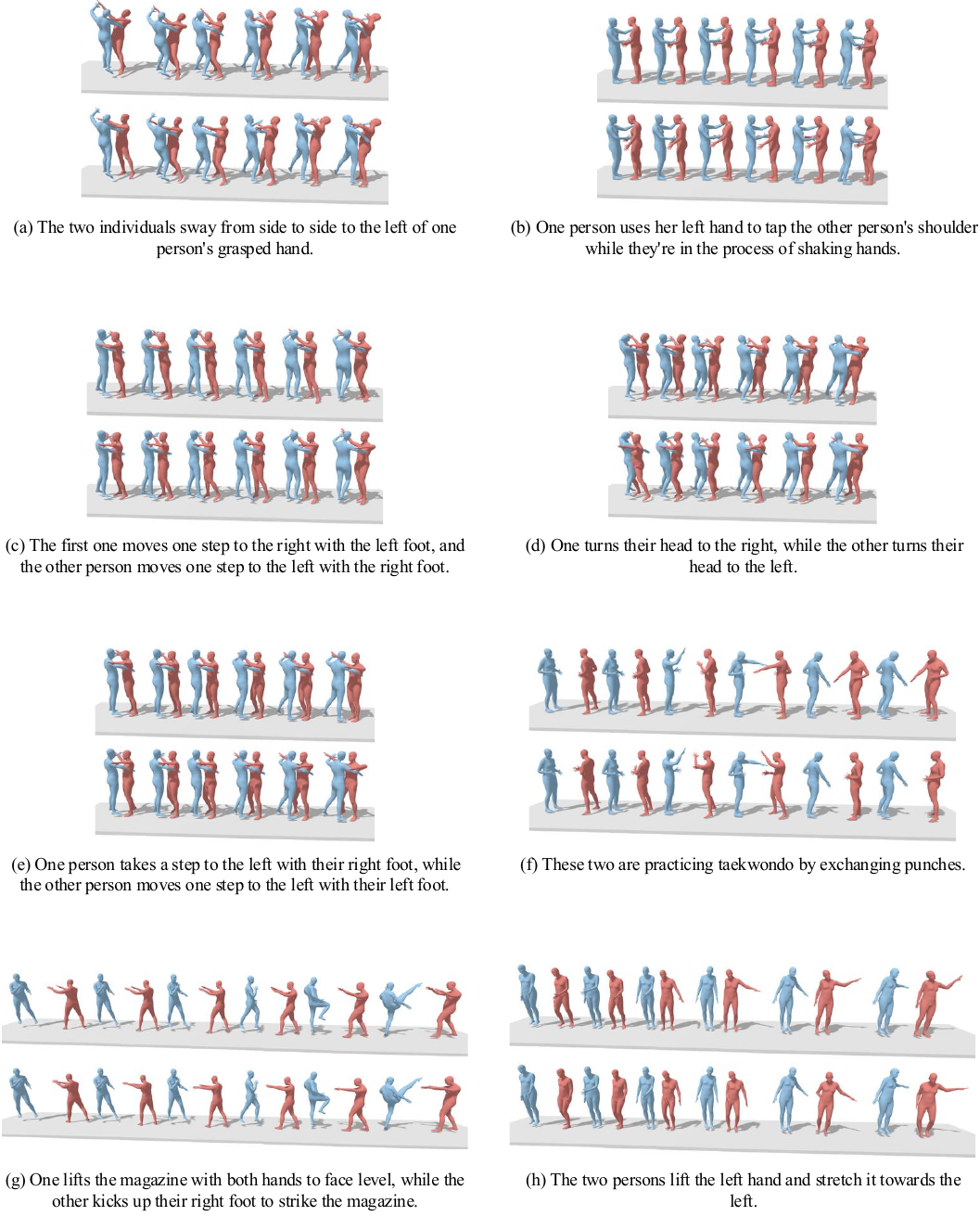}}  %
    \caption{\textbf{Qualitative results of our \texttt{DMF} on the InterHuman \cite{interhuman} dataset: Part I.} For each case, the top row shows the ground truth, and the bottom row shows the reaction generated by our \texttt{DMF}.}
    \label{supp_fig:E1}
\end{figure}

\begin{figure}[!tp]
    \centering
    \makebox[\linewidth][c]{\includegraphics[width=\dimexpr\paperwidth-2in\relax,height=\DMFSuppPlateHeight\textheight,keepaspectratio]{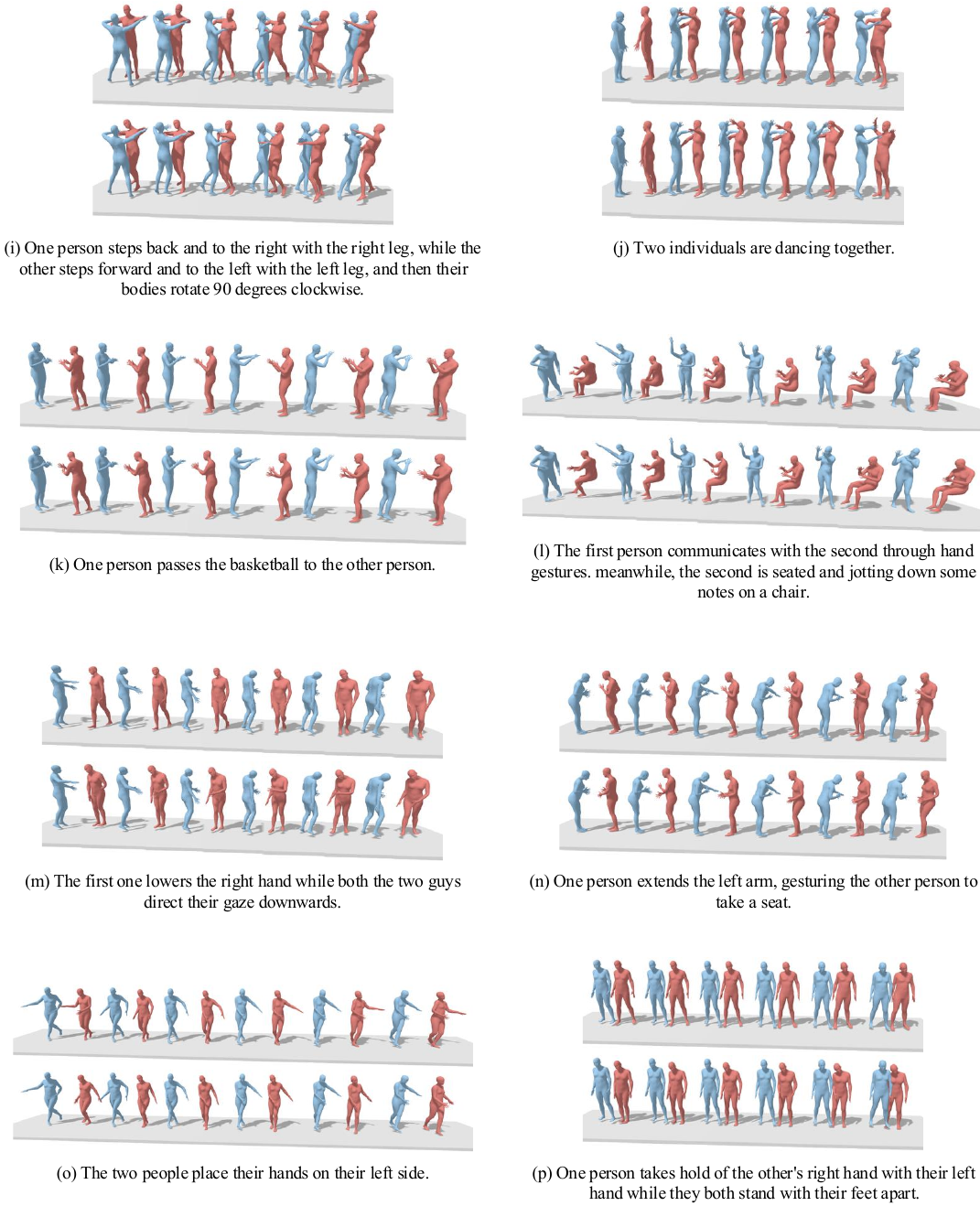}}  %
    \caption{\textbf{Qualitative results of our \texttt{DMF} on the InterHuman \cite{interhuman} dataset: Part II.} For each case, the upper row presents the ground truth, while the lower row presents the reaction generated by our \texttt{DMF}.}
    \label{supp_fig:E2}
\end{figure}

\begin{figure}[!tp]
    \centering
    \makebox[\linewidth][c]{\includegraphics[width=\dimexpr\paperwidth-2in\relax,height=\DMFSuppPlateHeight\textheight,keepaspectratio]{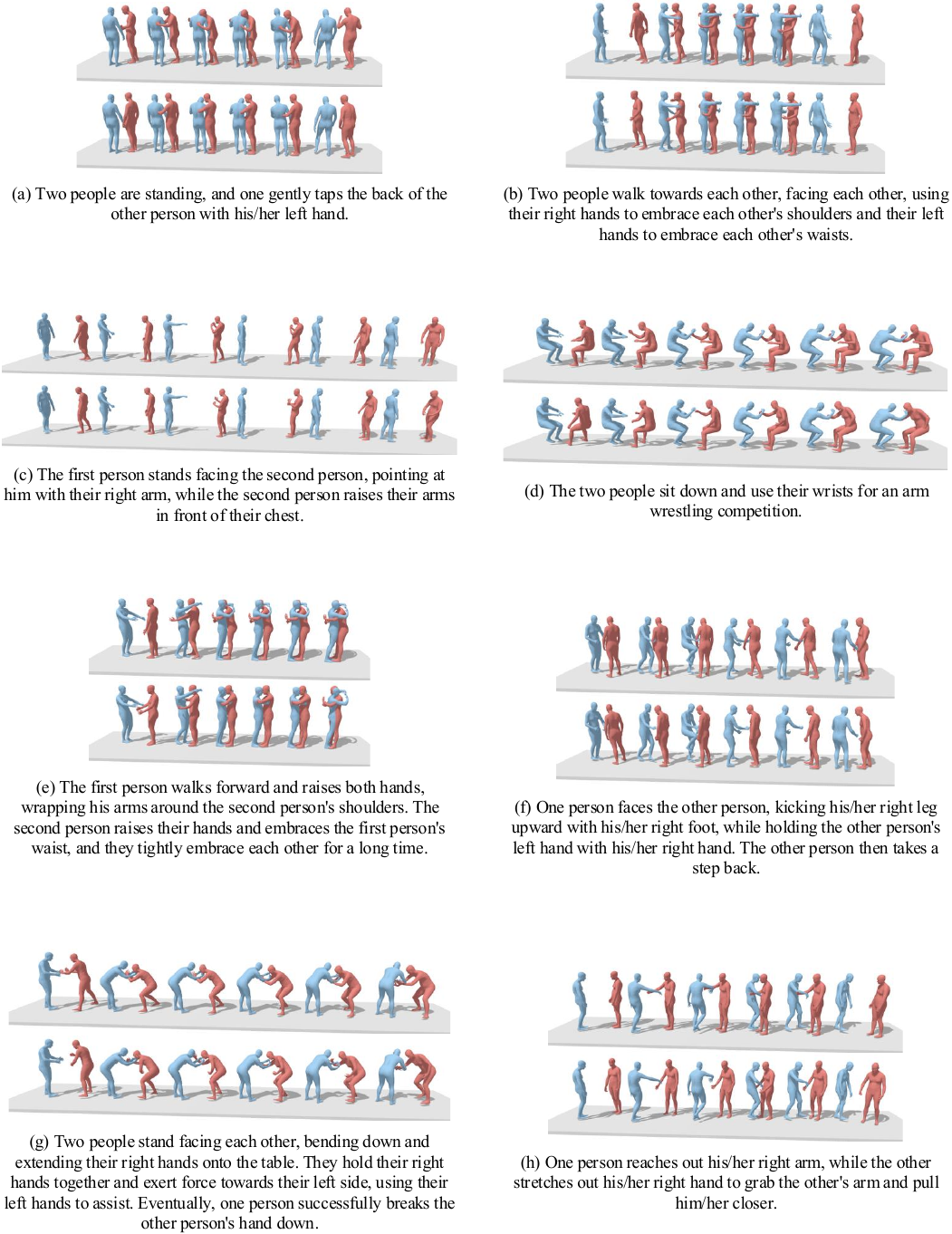}}  %
    \caption{\textbf{Qualitative results of our \texttt{DMF} on the InterX \cite{interx} dataset: Part I.} For each case, the upper row presents the ground truth, while the lower row presents the reaction generated by our \texttt{DMF}.}
    \label{supp_fig:Ex3}
\end{figure}

\begin{figure}[!tp]
    \centering
    \makebox[\linewidth][c]{\includegraphics[width=\dimexpr\paperwidth-2in\relax,height=\DMFSuppPlateHeight\textheight,keepaspectratio]{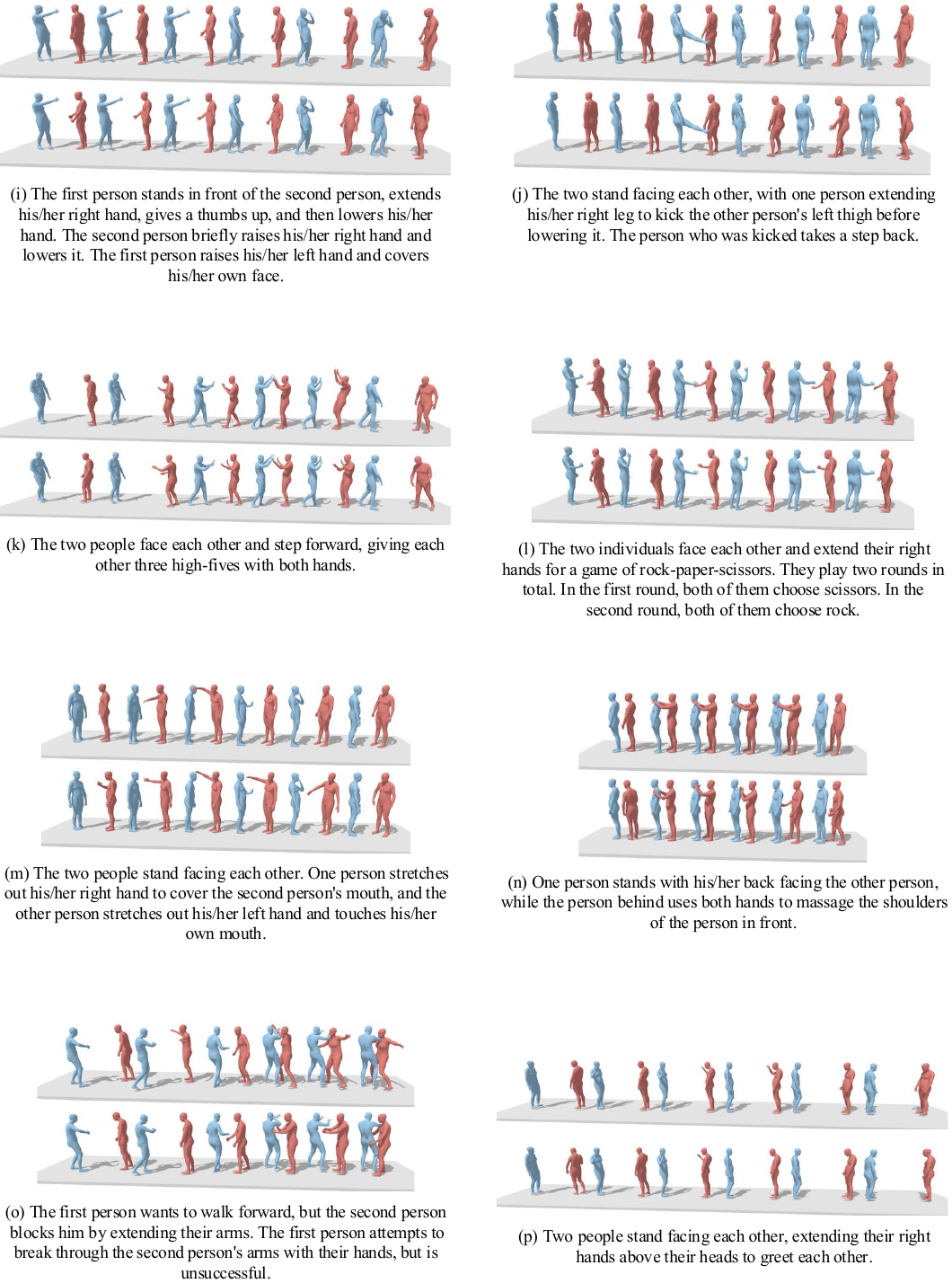}}  %
    \caption{\textbf{Qualitative results of our \texttt{DMF} on the InterX \cite{interx} dataset: Part II.} For each case, the upper row presents the ground truth, while the lower row presents the reaction generated by our \texttt{DMF}.}
    \label{supp_fig:Ex4}
\end{figure}

\begin{figure}[!tp]
    \centering
    \sbox{\DMFplatebox}{\includegraphics[width=\linewidth,height=\DMFSuppPlateHeight\textheight,keepaspectratio]{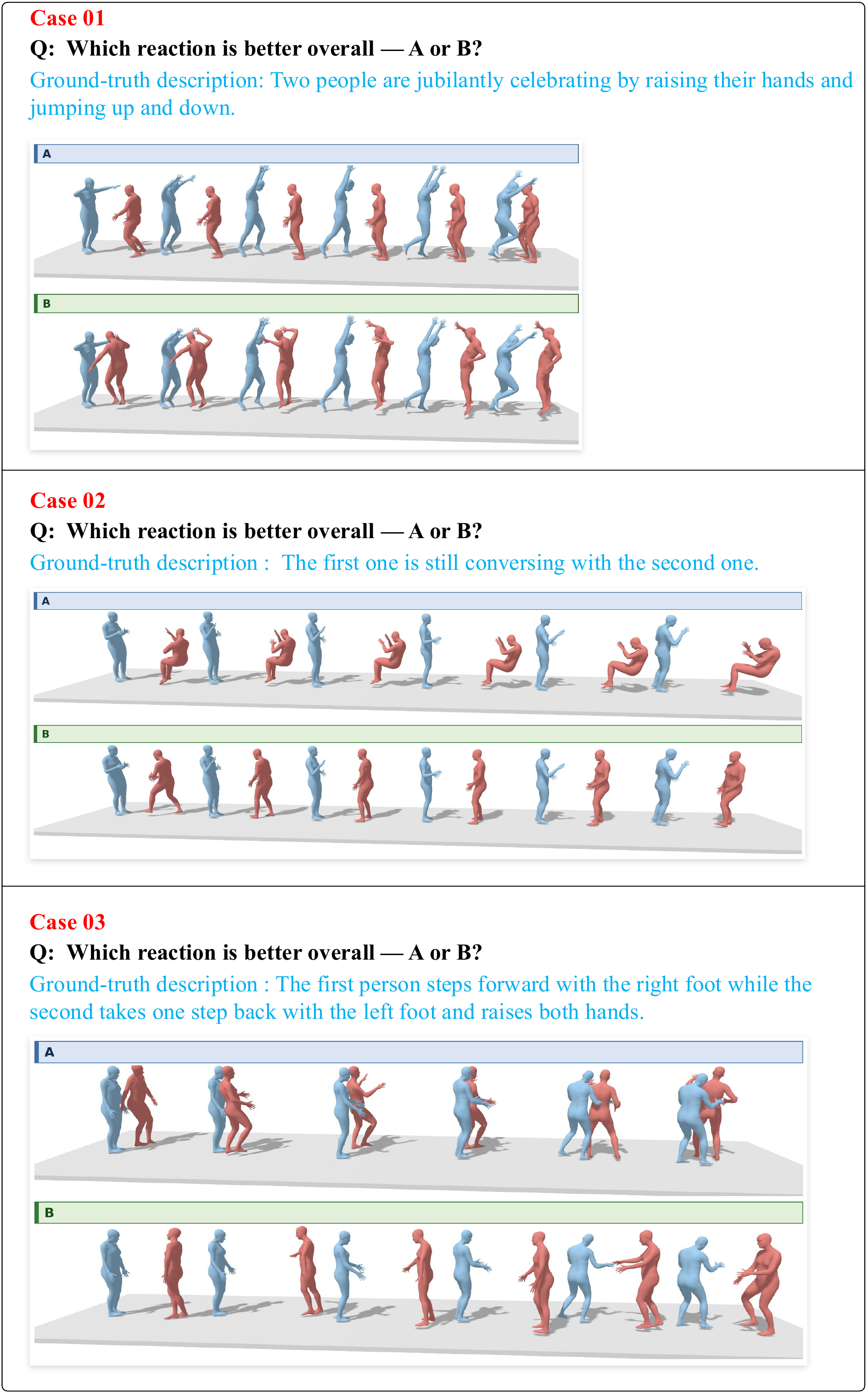}}
    \usebox{\DMFplatebox}
    \captionsetup{width=\wd\DMFplatebox}
    \caption{\textbf{The questionnaire used in our user study.} We show all the fifteen cases in Figures~\ref{supp_fig:ques1}
to~\ref{supp_fig:ques5}. For each case, we present participants
with the ground-truth textual description and two reactions
(A and B) generated by ARMFlow and \textsc{DMF}, and ask
them to choose the better one.}
    \label{supp_fig:ques1}
\end{figure}

\begin{figure}[!tp]
    \centering
    \sbox{\DMFplatebox}{\includegraphics[width=\linewidth,height=\DMFSuppPlateHeight\textheight,keepaspectratio]{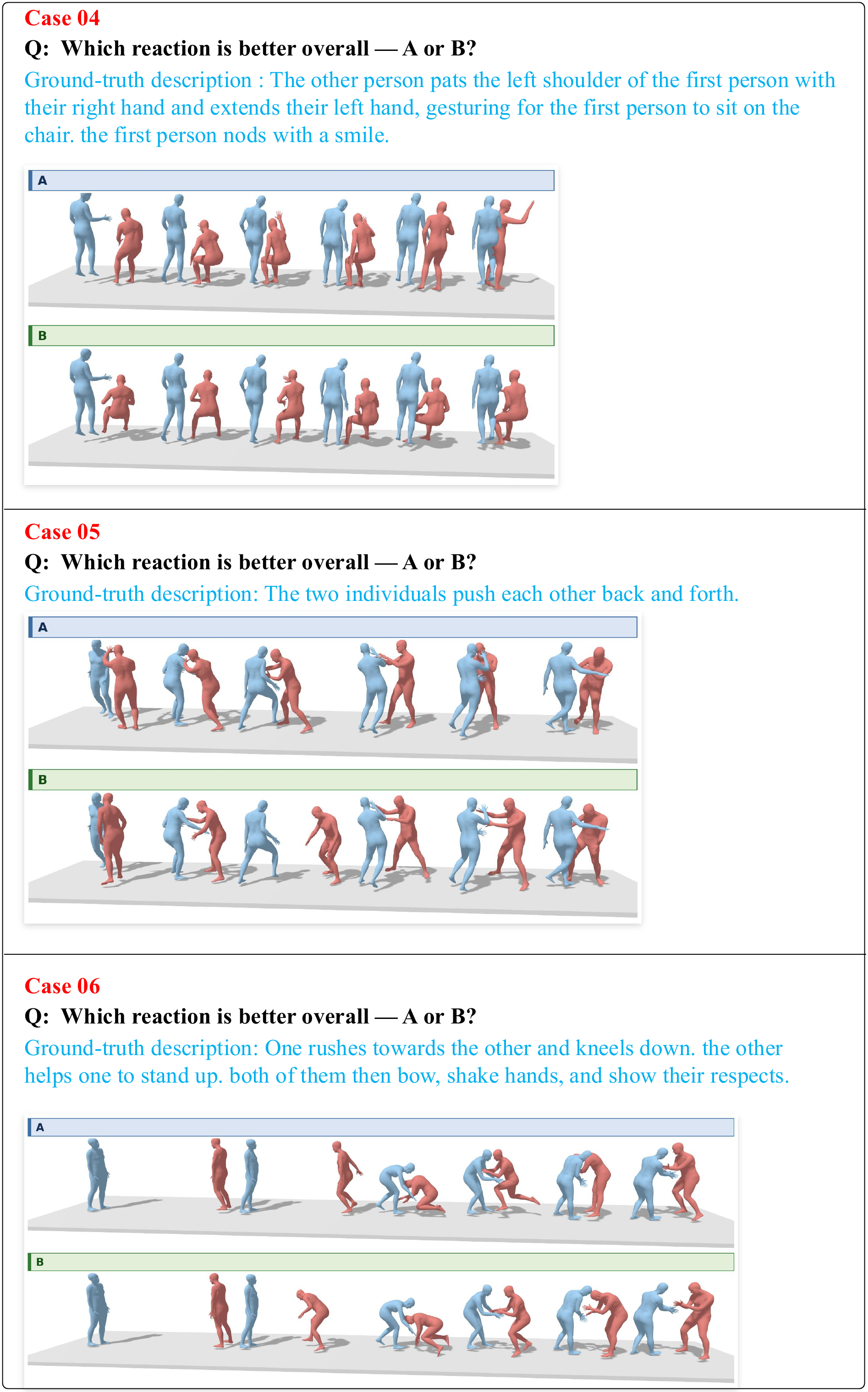}}
    \usebox{\DMFplatebox}
    \captionsetup{width=\wd\DMFplatebox}
    \caption{\textbf{The questionnaire used in our user study (continued).}}
    \label{supp_fig:ques2}
\end{figure}

\begin{figure}[!tp]
    \centering
    \sbox{\DMFplatebox}{\includegraphics[width=\linewidth,height=\DMFSuppPlateHeight\textheight,keepaspectratio]{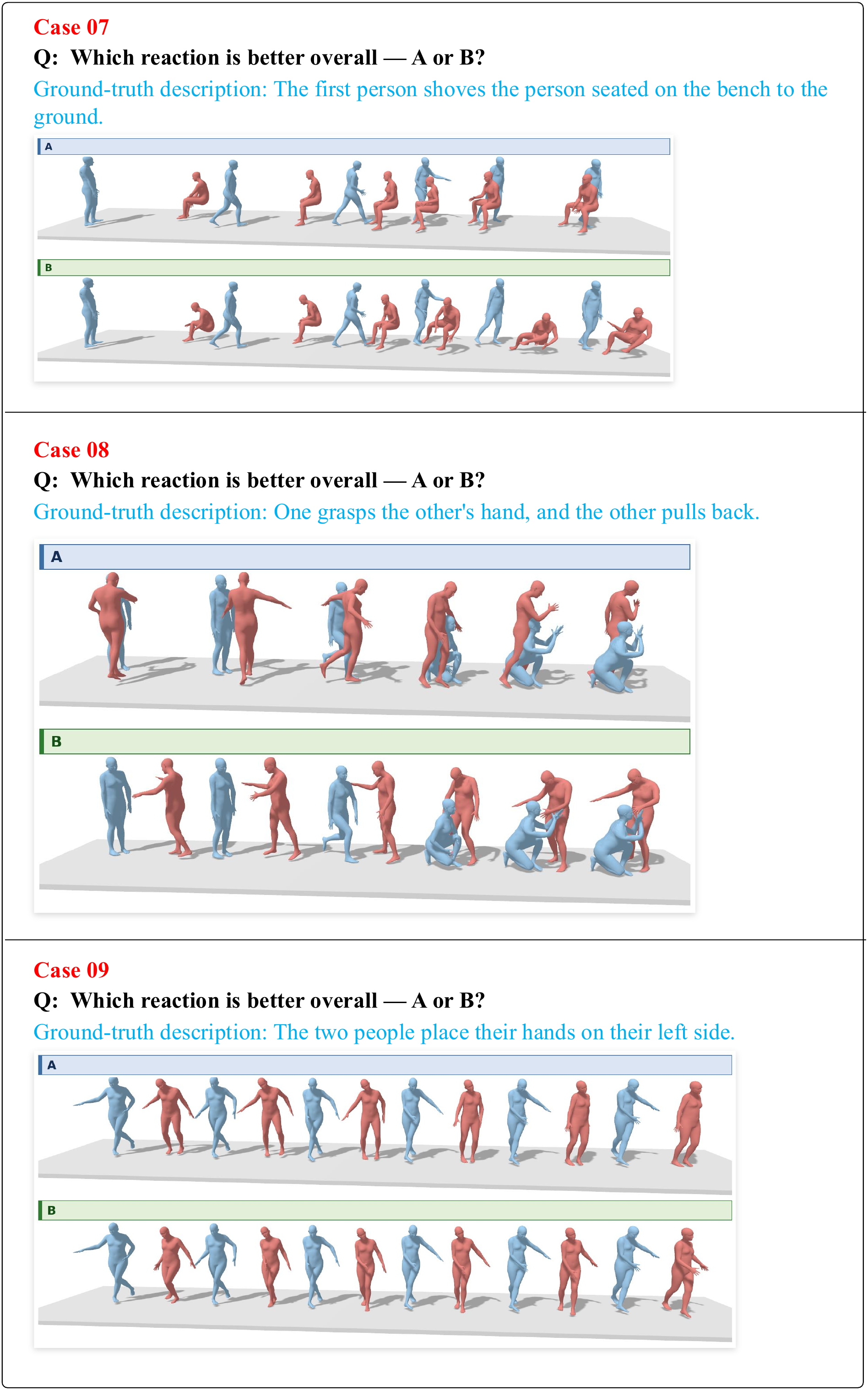}}
    \usebox{\DMFplatebox}
    \captionsetup{width=\wd\DMFplatebox}
    \caption{\textbf{The questionnaire used in our user study (continued).}}
    \label{supp_fig:ques3}
\end{figure}

\begin{figure}[!tp]
    \centering
    \sbox{\DMFplatebox}{\includegraphics[width=\linewidth,height=\DMFSuppPlateHeight\textheight,keepaspectratio]{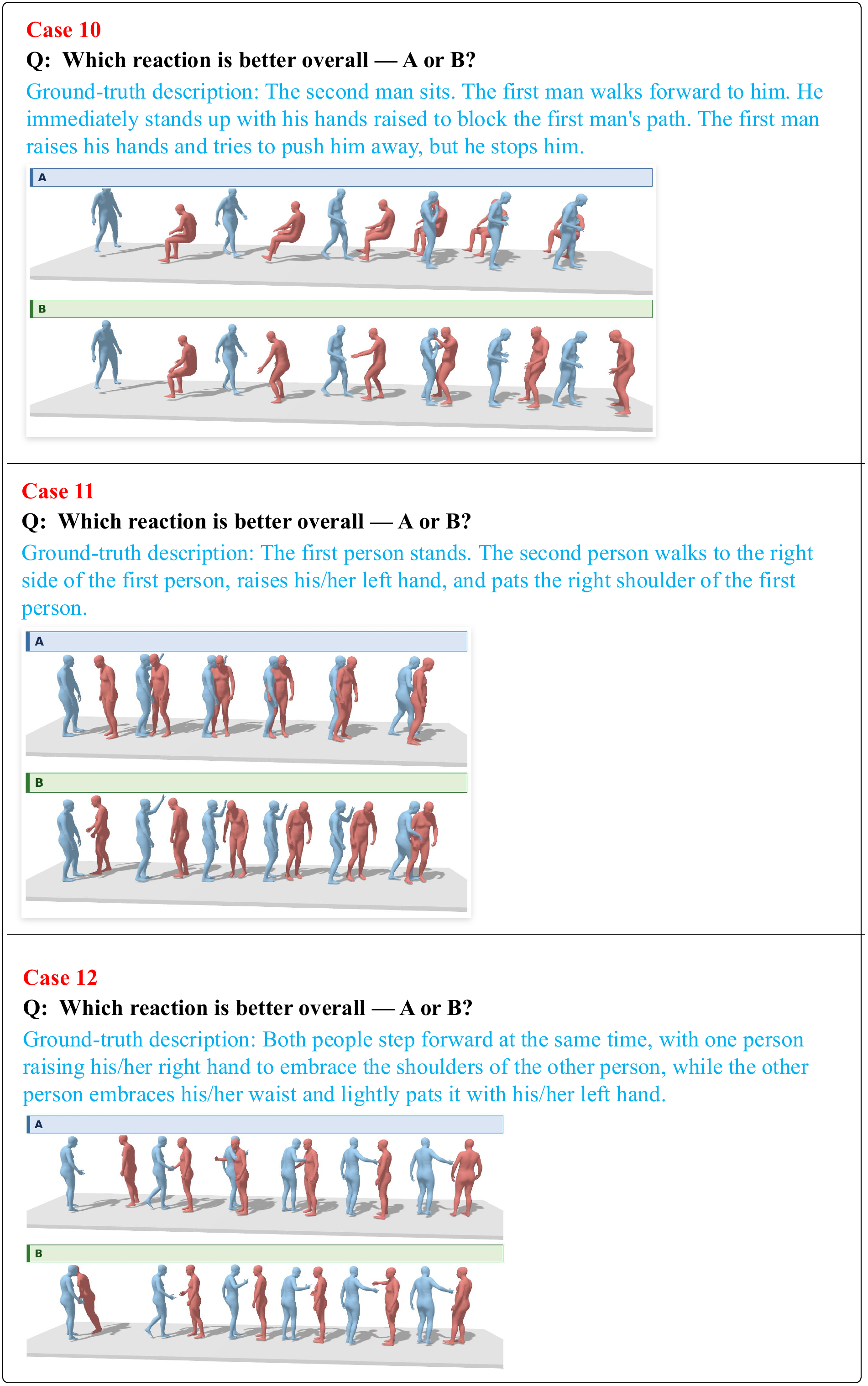}}
    \usebox{\DMFplatebox}
    \captionsetup{width=\wd\DMFplatebox}
    \caption{\textbf{The questionnaire used in our user study (continued).}}
    \label{supp_fig:ques4}
\end{figure}

\begin{figure}[!tp]
    \centering
    \sbox{\DMFplatebox}{\includegraphics[width=\linewidth,height=\DMFSuppPlateHeight\textheight,keepaspectratio]{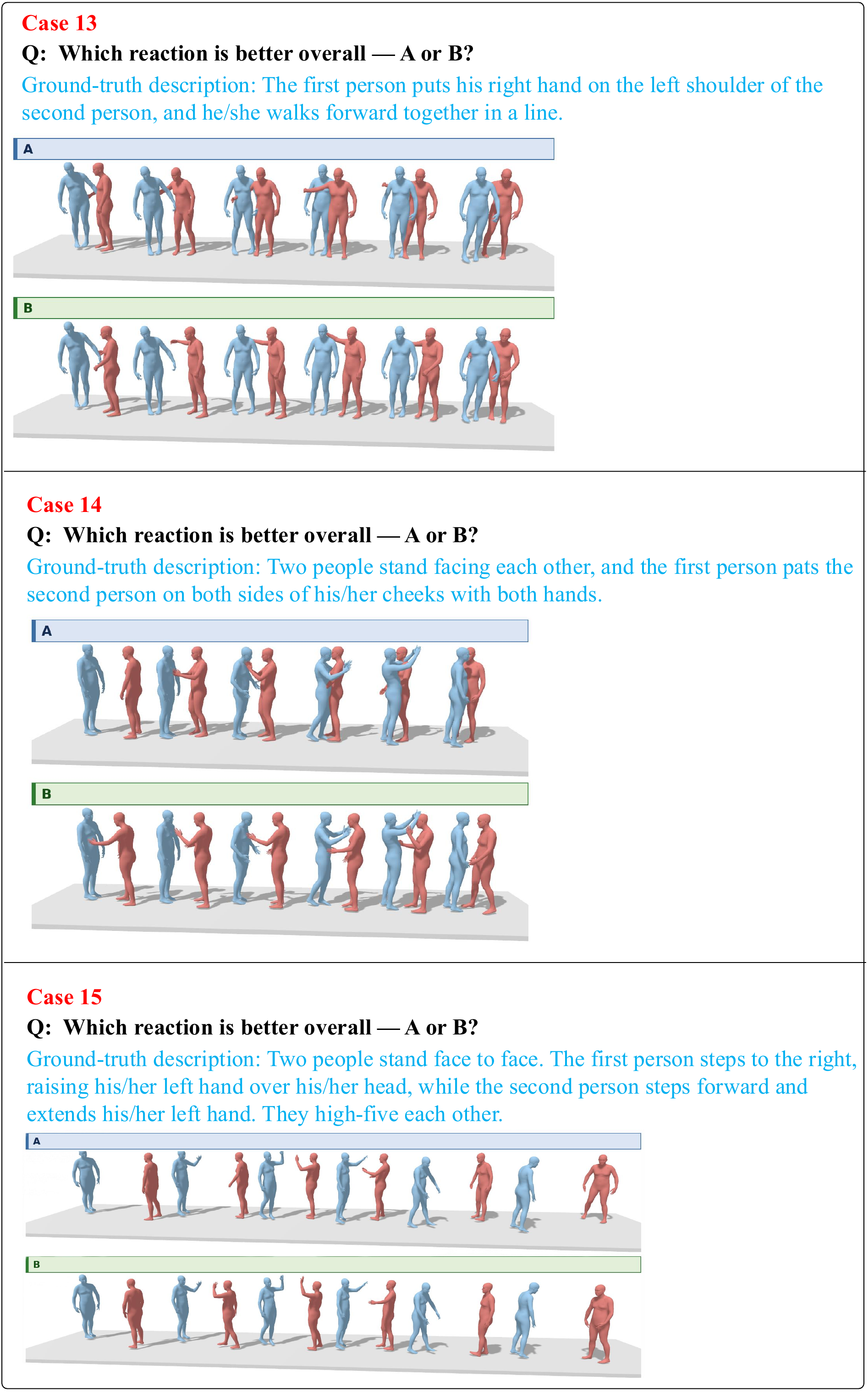}}
    \usebox{\DMFplatebox}
    \captionsetup{width=\wd\DMFplatebox}
    \caption{\textbf{The questionnaire used in our user study (continued).}}
    \label{supp_fig:ques5}
\end{figure}

\end{document}